\pdfoutput=1
\documentclass[letterpaper]{article}
\usepackage[preprint]{aaai2027}
\usepackage[hyphens]{url}
\usepackage{graphicx}
\usepackage{natbib}
\usepackage{caption}
\usepackage{microtype}
\usepackage{algorithm}
\usepackage{algpseudocode}
\usepackage{newfloat}
\usepackage{amsfonts}
\usepackage{amsmath}
\usepackage{amssymb}
\usepackage{booktabs}
\usepackage{tabularx}
\usepackage{multirow}
\usepackage{float}
\usepackage{placeins}
\DeclareCaptionStyle{ruled}{labelfont=normalfont,labelsep=colon,strut=off}

\algnewcommand{\algorithmicinitialize}{\textbf{Initialize:}}
\algnewcommand{\Initialize}{\item[\algorithmicinitialize]}

\makeatletter
\g@addto@macro\@reinserts{%
  \ifvoid\aaai@thanksins\else\insert\aaai@thanksins{\unvbox\aaai@thanksins}\fi
  \ifvoid\aaai@copyrightins\else\insert\aaai@copyrightins{\unvbox\aaai@copyrightins}\fi}
\makeatother

\title{Closing the Replay--Policy Loop: Adaptive Replay Curriculum and Future-Guided Policy Optimization for Online Goal-Conditioned Reinforcement Learning}
\author{
    Xuerui Wang\textsuperscript{\rm 1}\equalcontrib,
    Haodong Lu\textsuperscript{\rm 2}\equalcontrib,
    Jintao Rong\textsuperscript{\rm 3,4}\corresponding,
    Bolin Ren\textsuperscript{\rm 5},
    Kang Dang\textsuperscript{\rm 5},
    Xiaocan Li\textsuperscript{\rm 2}\corresponding
}
\affiliations{
    \textsuperscript{\rm 1}Cornell University, Ithaca, NY, USA\\
    \textsuperscript{\rm 2}University of Toronto, Toronto, ON, Canada\\
    \textsuperscript{\rm 3}Udeer.ai, Hangzhou, China\\
    \textsuperscript{\rm 4}Zhejiang University, Hangzhou, China\\
    \textsuperscript{\rm 5}Xi'an Jiaotong-Liverpool University, Suzhou, China\\
    jintao@udeer.ai, hsiaotsan.li@alumni.utoronto.ca
}

\begin{document}

\maketitle

\begin{figure*}[t]
    \centering
    \includegraphics[width=\textwidth]{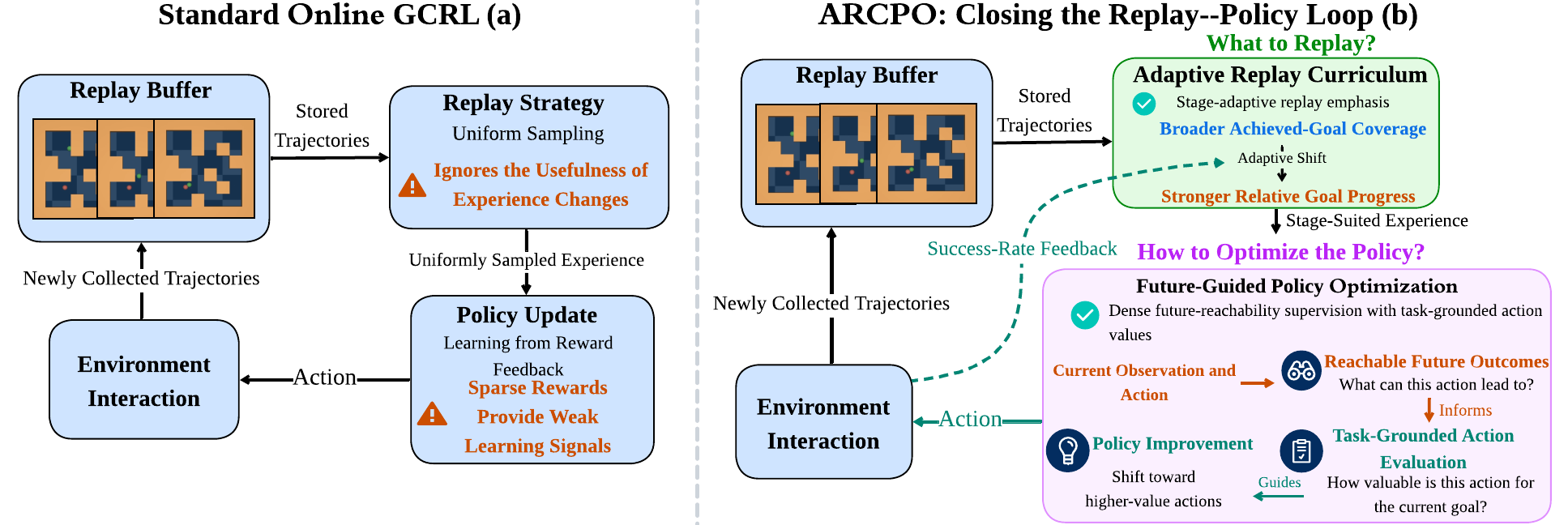}
    \caption{Learning intuition behind ARCPO. (a) A conventional uniform-replay online GCRL pipeline. (b) ARCPO closes the replay--policy loop by adapting the replay distribution to the recent success rate and using both reachable future outcomes and reward-grounded action values to guide policy updates.}
    \label{fig:intuition}
\end{figure*}

\begin{abstract}

In long-horizon sparse-reward tasks, online goal-conditioned reinforcement learning (GCRL) agents may struggle to escape a prolonged cold-start regime, even as newly collected trajectories continue to accumulate in the replay buffer. This challenge raises two coupled questions: which trajectories in the replay buffer are more informative at the agent’s current learning stage, and how should actions be evaluated when rewards are sparse and delayed? We present ARCPO, an online feedback framework in which Adaptive Replay Curriculum and Future-Guided Policy Optimization operate within a unified replay–policy loop. The replay curriculum first prioritizes trajectories with broader achieved-goal coverage to encourage exploration. As training proceeds, the curriculum shifts its emphasis toward trajectories with higher goal-related progress. The pace of this shift adapts to the agent's recent success rate from rollout history. Future-guided policy optimization combines dense supervision from future outcomes with reward-grounded value estimation, allowing reachable-future information and task rewards to jointly inform the evaluation of current actions and steer the policy towards higher-value actions despite sparse and delayed reward feedback. Across 16 navigation, manipulation, and locomotion tasks from Gymnasium-Robotics and JaxGCRL, ARCPO improves learning efficiency and final success rates over existing baselines, with the largest gains on long-horizon mazes and challenging manipulation tasks.

\end{abstract}

\begin{links}
    \link{Code}{https://github.com/Xuerui-Wang-oss/ARCPO}
\end{links}

\section{Introduction}
Goal-conditioned reinforcement learning (GCRL) aims to learn a policy that can pursue different desired goals within a shared environment~\cite{andrychowicz2017hindsight,liu2022goal}. In online GCRL, the agent must continually collect trajectories through interaction while updating its policy using replayed experience~\cite{wei2017online,nair2020awac}. This learning process becomes particularly difficult in long-horizon sparse-reward tasks, as successful outcomes are rare and the consequences of an action may become observable only after many steps. Effective online learning must therefore address two questions simultaneously: (i) which experiences are most useful at the agent's current learning stage, and (ii) how should present actions be evaluated when reward feedback is sparse and delayed?

 These questions give rise to two tightly coupled learning bottlenecks, as illustrated in Figure~\ref{fig:intuition}(a). On the replay side, trajectories differ substantially in their utility for policy learning, and their relative utility changes with the agent's competence. Existing replay-oriented approaches improve experience utilization through goal relabeling~\cite{andrychowicz2017hindsight}, fixed-rate curriculum scheduling~\cite{fang2019curriculum}, diversity-aware selection~\cite{dai2021diversity}, or success-gated curricula over diversity and quality scores~\cite{wang2026acdc}. However, these methods primarily modify which experiences are replayed while leaving the downstream critic formulation largely unchanged. On the critic side, sparse rewards yield weak and delayed TD targets~\cite{lillicrap2020continuous}, making it difficult to evaluate action values. Critic-oriented methods provide denser structural signals by relating current observation--action pairs to future goals through classification-based~\cite{eysenbach2021clearning}, contrastive~\cite{eysenbach2022contrastive,zheng2024contrastive}, or quasimetric objectives~\cite{wang2023optimal}, but typically treat the replay distribution as given. Treating these bottlenecks independently may overlook an online feedback loop: the replay distribution shapes the minibatches used to update the critic and actor, and critic-guided policy updates influence the trajectories collected next.

As illustrated in Figure~\ref{fig:intuition}(b), we propose \textbf{ARCPO}, which couples \textbf{A}daptive \textbf{R}eplay \textbf{C}urriculum with Future-Guided \textbf{P}olicy \textbf{O}ptimization. The replay curriculum initially emphasizes trajectories with greater achieved-goal diversity to support broader goal-space exploration, and progressively shifts toward trajectories with stronger relative goal progress to emphasize goal-directed exploitation as learning advances. The pace of this shift adapts to the agent's current exploratory-rollout success rate relative to its recent history. Using the resulting stage-suited experience, future-guided policy optimization learns reachability structure from future achieved goals and grounds action-value estimation in task rewards, providing informative signals that steer the policy towards higher-value actions under sparse and delayed feedback. The updated policy then collects new experience, and its performance feedback adapts the subsequent replay curriculum, closing the replay--policy loop.

Across 16 tasks from Gymnasium-Robotics and JaxGCRL, ARCPO achieves the highest final success rates on the most challenging long-horizon tasks and the highest family-averaged normalized areas under the success-rate curves (AUCs), while remaining competitive with strong baselines on easier tasks. Our contributions are threefold:
\begin{itemize}
    \item We introduce ARCPO based on a simple learning intuition: an online agent should replay experience suited to its current learning stage and improve its policy by considering both the future outcomes associated with current actions and the value of those actions for achieving the desired goal. The updated policy then collects new experience and provides performance feedback to adapt subsequent replay, closing the replay--policy loop.

    \item We formalize this intuition in a unified framework. Adaptive Replay Curriculum adapts the replay distribution to the agent's evolving learning stage, while Future-Guided Policy Optimization combines future-outcome information with reward-grounded action values to guide policy improvement.

    \item We empirically evaluate ARCPO against multiple online GCRL baselines across 16 tasks from two benchmarks. Comparisons of final success rates, normalized AUCs, and learning curves show improved final performance and sample efficiency on challenging tasks. Actor-guiding critic-signal diagnostics and component ablations provide further evidence for the quality of the learned critic signal and the complementary contributions of ARCPO's two components.
\end{itemize}

\begin{figure*}[t]
    \centering
    \includegraphics[width=\textwidth]{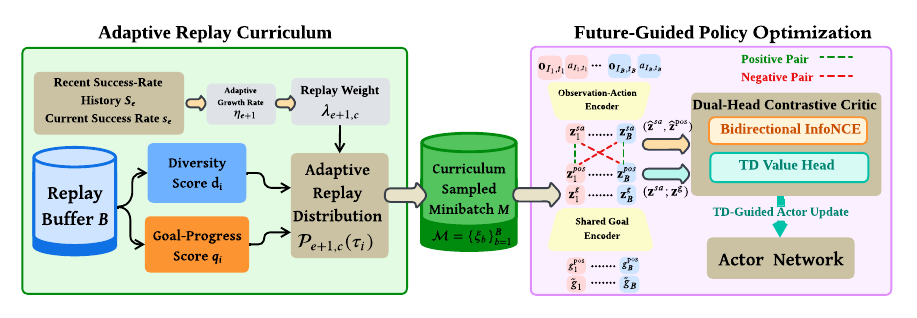}
    \caption{Overview of ARCPO, which couples a success-rate adaptive replay curriculum with future-guided policy optimization. The replay curriculum constructs stage-suited minibatches from the replay buffer, while a dual-head critic combines bidirectional InfoNCE for future-reachability supervision with reward-grounded TD value learning to guide actor updates.}
    \label{fig:overview}
\end{figure*}

\section{Related Work}
\paragraph{Replay Adaptation in Online GCRL.}
Hindsight Experience Replay (HER)~\cite{andrychowicz2017hindsight} relabels replayed transitions with achieved goals, enabling unsuccessful trajectories to provide informative learning signals under sparse rewards. Energy-Based Hindsight Experience Prioritization (HER-EBP)~\cite{zhao2018energy} prioritizes trajectories according to the physical trajectory energy of the manipulated object. Curriculum-guided Hindsight Experience Replay (CHER)~\cite{fang2019curriculum} selects hindsight experiences based on the goal proximity and diversity-based curiosity, and gradually shifts their relative contributions using a predefined exponential growth schedule over training episodes. Diversity-based Trajectory and Goal Selection with HER (DTGSH)~\cite{dai2021diversity} uses determinantal point processes~\cite{kulesza2012determinantal} to prioritize trajectories based on achieved-goal diversity and $k$-DPPs to select transitions with diverse goals, whereas Failed-Goal-Aware HER (FAHER)~\cite{kim2024clustering} clusters trajectories according to their failed goals and prioritizes potentially informative episodes. ACDC~\cite{wang2026acdc} combines DPP-based diversity with a goal-distance quality score and adjusts their relative weighting using fixed success-rate thresholds. However, prior methods rely on fixed prioritization criteria, a predefined training schedule, or fixed success-rate thresholds. In contrast, ARC adjusts the shift from diversity-driven exploration to progress-driven exploitation based on the agent's success rate relative to its recent performance history.

\paragraph{Goal-Reachability and Value Learning.}
C-Learning~\cite{eysenbach2021clearning} formulates goal reaching as discounted future-state density estimation and learns a classifier that distinguishes future states of a state-action pair from random states.
Contrastive Reinforcement Learning (CRL)~\cite{eysenbach2022contrastive} further connects contrastive learning~\cite{laskin2020curl} to goal-conditioned value estimation. However, its Monte Carlo~\cite{james1980monte} objective learns future-state associations observed within sampled trajectories and provides no explicit mechanism for propagating reachability information across separate trajectory fragments. TD-InfoNCE~\cite{zheng2024contrastive} addresses this limitation through a recursively bootstrapped contrastive objective that enables temporal stitching across trajectory segments. In a different direction, Quasimetric Reinforcement Learning~\cite{wang2023optimal} represents directed goal-reaching costs through an asymmetric quasimetric structure. ARCPO takes a different path by assigning complementary roles to the contrastive and TD objectives: bidirectional InfoNCE~\cite{bortkiewicz2025accelerating} provides future-goal structural supervision, while a reward-grounded TD value head uses the observation--action and goal representations jointly trained by both objectives to estimate goal-conditioned action values for actor updates.

\section{Methodology}

\subsection{Adaptive Replay Curriculum (ARC)}

\paragraph{Diversity Score}
As shown in  Figure~\ref{fig:overview}, we motivated by prior works on diversity-aware experience replay~\cite{dai2021diversity}, we quantify trajectory diversity through the within-trajectory dispersion of task-related achieved goals. For each trajectory $\tau_i$ containing $L_i$ valid transitions and hence $L_i+1$ valid achieved goals $g^{\mathrm{ac}}_{i,t}$, we denote its task-relevant achieved-goal representation at timestep $t$ by $\mathbf{x}_{i,t}=\Pi(g^{\mathrm{ac}}_{i,t})$, where $\Pi(\cdot)$ preserves all goal dimensions.
We first compute the centroid of each trajectory \(\tau_i\):
\begin{equation}
    \bar{\mathbf{x}}_i = \frac{1}{L_i+1}
    \sum_{t=0}^{L_i}\mathbf{x}_{i,t}.
\end{equation}

The diversity score $d_i\equiv d(\tau_i)$ is then defined as the mean squared deviation of the
achieved goals from this centroid:
\begin{equation}
    d_i =
    \frac{1}{L_i+1}\sum_{t=0}^{L_i}
    \left\|\mathbf{x}_{i,t}-\bar{\mathbf{x}}_i\right\|_2^2.
\end{equation}

Consequently, trajectories whose achieved goals are more widely dispersed around their centroids receive higher diversity scores $d_i$, whereas trajectories concentrated within smaller regions of the achieved-goal space receive lower scores $d_i$.

\paragraph{Goal-Progress Score }
We evaluate the trajectory's goal progress through its relative terminal distance to the desired goal, normalized by the corresponding initial goal distance. For trajectory $\tau_i$, let $\mathbf{y}_i=\Pi(g_i)$ denote the task-relevant representation of the desired goal $g_i$. We first compute the relative terminal goal distance:
\begin{equation}
    \rho_i =
    \frac{
        \left\|\mathbf{x}_{i,L_i}-\mathbf{y}_i\right\|_2
    }{
        \left\|\mathbf{x}_{i,0}-\mathbf{y}_i\right\|_2+\epsilon
    },
\end{equation}
where $\mathbf{x}_{i,0}=\Pi(g^{\mathrm{ac}}_{i,0})$ and $\mathbf{x}_{i,L_i}=\Pi(g^{\mathrm{ac}}_{i,L_i})$ denote the task-relevant representations of the initial and terminal achieved goals in \(\tau_i\). $\|\cdot\|_2$ denotes the Euclidean norm; $\epsilon=10^{-8}$ ensures numerical stability. We then map this relative remaining distance to the trajectory goal-progress score:
\begin{equation}
    q_i\equiv q_{\tau_i}  =
    \exp\left(
        -\frac{\rho_i^2}{2\sigma_{\mathrm{rel}}^2}
    \right),
\end{equation}
where $\sigma_{\mathrm{rel}}=0.5$. Since smaller $\rho_i$ indicates better progress and $\rho_i\geq 0$ is unbounded above, the Gaussian kernel maps it to a bounded, higher-is-better score $q_i\in(0,1]$.

\subsubsection{Adaptive Weighting Mechanism}
Let $\mathcal{B}=\{\tau_i\}_{i=1}^{N}$ denote the current replay buffer that contains $N$ trajectories. Considering that the \textit{diversity} and \textit{goal-progress} scores have different numerical scales, we normalize each score over the replay buffer as $\tilde{d}_i=\frac{d_i+\epsilon}{\sum_{j=1}^{N}(d_j+\epsilon)}$ and $\tilde{q}_i=\frac{q_i+\epsilon}{\sum_{j=1}^{N}(q_j+\epsilon)}$. We then adaptively combine these normalized scores over training.

Specifically, let $c\in\{0,\ldots,C-1\}$ index the training cycles within epoch $e$, where $C$ is the number of cycles per epoch, and let $\lambda_{e,c}\geq 0$ denote the curriculum weighting coefficient held fixed throughout cycle $c$. The corresponding replay distribution is defined as
\begin{equation}
\begin{aligned}
    P_{e,c}(\tau_i)
    &=
    \frac{
        \tilde{d}_i+\lambda_{e,c}\tilde{q}_i}{1+\lambda_{e,c}}
    =
    \frac{1}{1+\lambda_{e,c}}\tilde{d}_i
    +
    \frac{\lambda_{e,c}}{1+\lambda_{e,c}}\tilde{q}_i .
\end{aligned}
\end{equation}

Because $\sum_i\tilde{d}_i=\sum_i\tilde{q}_i=1$, $P_{e,c}$ defines a valid categorical distribution over the trajectories in $\mathcal{B}$. After completing all gradient updates in cycle $c$, we update the curriculum weighting coefficient as
\begin{equation}
\begin{gathered}
    \lambda_{e,c+1}
    =
    \min\left\{
        \lambda_{\max},
        \lambda_{e,c}
        \exp\left(\frac{\eta_e}{C}\right)
    \right\},\\
    \lambda_{e+1,0}=\lambda_{e,C},
    \qquad
    \lambda_{1,0}=\lambda_0 .
\end{gathered}
\end{equation}

Here, $\eta_e$ denotes the adaptive curriculum update rate for epoch $e$ and remains fixed throughout that epoch. Before the curriculum weighting coefficient reaches its upper bound $\lambda_{\max}$, the per-cycle factor $\exp(\frac{\eta_e}{C})$ compounds over the $C$ cycles to yield the intended epoch-level factor $\exp(\eta_e)$. We set $\lambda_0=0.1$, $\lambda_{\max}=5$, and the fixed base log-growth rate $\eta_{\mathrm{base}}\approx0.026$, with $\eta_1=\eta_{\mathrm{base}}$.

Unlike predefined curriculum schedules~\cite{fang2019curriculum}, ARC adapts the subsequent update rate $\eta_{e+1}$ according to the agent's training performance. After completing epoch $e$, let $s_e$ denote the success rate of the exploratory rollouts collected in that epoch, and define its history as:
\begin{equation}
    k_e=\max\{1,e-H+1\},
    \qquad
    \mathcal{S}_e=
    \left(s_{k_e},s_{k_e+1},\ldots,s_e\right),
\end{equation}
where $k_e$ is the starting index of the recent success-rate history window, $H=50$ is the maximum history length, and $m=5$ is the minimum number of success-rate observations. During the cold start, when
$|\mathcal{S}_e|<m$ or $\max\mathcal{S}_e\leq\epsilon_s$, we set the
target rate to
$\bar{\eta}_e=0.5\eta_{\mathrm{base}}$. Otherwise, we compute the
self-calibrated thresholds as follows:
\begin{equation}
    \theta_e^{\mathrm{low}}
    =Q_{0.33}(\mathcal{S}_e),
    \qquad
    \theta_e^{\mathrm{high}}
    =Q_{0.66}(\mathcal{S}_e),
\end{equation}
where $Q_p$ denotes the empirical $p$-quantile, and then define:
\begin{equation}
    \bar{\eta}_e
    =
    \begin{cases}
        0.5\eta_{\mathrm{base}},
        & s_e<\theta_e^{\mathrm{low}}, \\[2pt]
        \eta_{\mathrm{base}},
        & \theta_e^{\mathrm{low}}
          \leq s_e\leq\theta_e^{\mathrm{high}}, \\[2pt]
        2\eta_{\mathrm{base}},
        & s_e>\theta_e^{\mathrm{high}}.
    \end{cases}
\end{equation}

To avoid abrupt rate changes near the quantile thresholds, we apply exponential smoothing~\cite{klinker2011exponential} with $\beta=0.7$ to obtain the update rate for the next epoch:
\begin{equation}
    \eta_{e+1}
    =
    \beta\eta_e+(1-\beta)\bar{\eta}_e.
\end{equation}
Consequently, the training-rollout success rate computed after epoch $e$ only affects the curriculum beginning in epoch $e+1$, avoiding look-ahead bias. At each update, trajectory indices are sampled with replacement based on the current curriculum distribution $P_{e,c}$, and a valid timestep is then drawn uniformly from each selected trajectory.

\subsection{Future-Guided Policy Optimization}

\subsubsection{Curriculum-Sampled Minibatch}
Given the $B$ transitions selected by ARC, let \((I_b,t_b)\) denote the source-trajectory index and timestep of the $b$-th transition, where $b\in\{1,\ldots,B\}$.  Following HER~\cite{andrychowicz2017hindsight}, we relabel a subset of transitions by replacing the original desired goal \(g_b\) with an achieved goal uniformly sampled from a later timestep of the same trajectory \(\tau_{I_b}\). This yields a possibly relabeled task goal \(\tilde g_b\) and a corresponding recomputed reward \(r_b\).

Independently of HER relabeling, we also sample the future achieved goal as the positive target for the bidirectional InfoNCE objective. Let \(L_{I_b}\) denote
the length of a trajectory \(\tau_{I_b}\) and define \(R_b = L_{I_b}-t_b\) as the number of  valid future offsets after timestep \(t_b\).
We sample the future offset \(K_b\) from a truncated geometric distribution~\cite{ferguson1965characterization,gan2024optimal} within the valid range \(\{1,\ldots,R_b\}\) as follows:
\begin{equation}
    \Pr(K_b=k\mid R_b)
    =
    \frac{(1-\gamma)\gamma^{k-1}}
         {1-\gamma^{R_b}},
    \qquad
    k\in\{1,\ldots,R_b\},
\end{equation}
where \(\gamma\in[0,1)\) is the discount factor. The corresponding
positive timestep and achieved goal are
\begin{equation}
\begin{aligned}
    t_b^{\mathrm{pos}} &= t_b + K_b,&
    g_b^{\mathrm{pos}}
    = g^{\mathrm{ac}}_{I_b,t_b^{\mathrm{pos}}}.
\end{aligned}
\end{equation}

After HER relabeling and positive-goal sampling, the resulting augmented curriculum-sampled minibatch is
\begin{equation}
\begin{aligned}
    \mathcal{M} &= \left\{\xi_b\right\}_{b=1}^{B},&
    \xi_b =
    \left(
        \mathbf{o}_{I_b,t_b},
        \mathbf{a}_{I_b,t_b},
        r_b,
        \mathbf{o}_{I_b,t_b+1},
        \tilde{g}_b,
        g_b^{\mathrm{pos}}
    \right).
\end{aligned}
\end{equation}

\subsubsection{Observation--Action and Goal Encoders}
We employ an observation--action encoder $f_{\psi}$ and a goal encoder
$\phi_{\omega}$ to map the two input modalities into a $d$-dimensional latent space. For the $b$-th minibatch sample, we define the representations as follows:
\begin{equation}
\begin{aligned}
    \mathbf{z}_b^{\mathrm{sa}}
        &=
        f_{\psi}\left(
            \mathbf{o}_{I_b,t_b},
            \mathbf{a}_{I_b,t_b}
        \right),\\
    \mathbf{z}_b^{\mathrm{g}}
        &=
        \phi_{\omega}\left(\tilde{g}_b\right),\\
    \mathbf{z}_b^{\mathrm{pos}}
        &=
        \phi_{\omega}\left(g_b^{\mathrm{pos}}\right),
\end{aligned}
\end{equation}
where $\mathbf{z}_b^{\mathrm{sa}}$, $\mathbf{z}_b^{\mathrm{g}}$, and
$\mathbf{z}_b^{\mathrm{pos}}\in\mathbb{R}^{d}$ denote the observation--action, task-goal, and future achieved-goal representations.
The two encoders have separate parameter sets $\psi$ and $\omega$, while the same goal encoder $\phi_{\omega}$ is used for both $\tilde{g}_b$ and $g_b^{\mathrm{pos}}$.

\def\roundtotwodecimals#1.#2#3#4#5\relax{%
    \ifnum#4<5
        #1.#2#3%
    \else
        \ifnum#3<9
            #1.#2\number\numexpr#3+1\relax
        \else
            \ifnum#2<9
                #1.\number\numexpr#2+1\relax0%
            \else
                \number\numexpr#1+1\relax.00%
            \fi
        \fi
    \fi
}
\newcommand{\twodecimal}[1]{%
    \expandafter\roundtotwodecimals#1000\relax
}

\newcommand{\resultcell}[2]{%
    \mbox{$\twodecimal{#1}\mathbin{\pm}\twodecimal{#2}$}%
}

\newcommand{\bestresultcell}[2]{%
    \mbox{$\mathbf{\twodecimal{#1}\mathbin{\pm}\twodecimal{#2}}$}%
}

\newcommand{\secondresultcell}[2]{%
    \mbox{$\underline{\twodecimal{#1}\mathbin{\pm}\twodecimal{#2}}$}%
}
\begin{table*}[t]
    \centering
    {%
    \fontsize{9}{9}\selectfont
    \setlength{\tabcolsep}{1.1mm}
    \renewcommand{\arraystretch}{1.1}

    \begin{tabular}{@{}l*{8}{c}@{}}
        \toprule
        & HER+DDPG
        & HER-EBP
        & CHER
        & DTGSH
        & CRL
        & QRL
        & TD-InfoNCE
        & \shortstack{\textbf{ARCPO}\\\textbf{(Ours)}} \\

        \midrule

        \multicolumn{9}{@{}l}{\textbf{Fetch}} \\

        \texttt{Reach}
        & \bestresultcell{1.00}{0.00}
        & \bestresultcell{1.000}{0.00}
        & \bestresultcell{1.000}{0.00}
        & \bestresultcell{1.000}{0.00}
        & \bestresultcell{1.000}{0.00}
        & \resultcell{0.98}{0.01}
        & \secondresultcell{0.988}{0.018}
        & \bestresultcell{1.000}{0.000} \\

        \texttt{Push}
        & \secondresultcell{0.999}{0.002}
        & \resultcell{0.970}{0.007}
        & \resultcell{0.990}{0.01}
        & \resultcell{0.996}{0.002}
        & \resultcell{0.713}{0.088}
        & \resultcell{0.628}{0.004}
        & \bestresultcell{1.000}{0.000}
        & \resultcell{0.99}{0.01} \\

        \shortstack[l]{\texttt{Pick}\\ \texttt{AndPlace}}
        & \resultcell{0.773}{0.200}
        & \resultcell{0.782}{0.011}
        & \resultcell{0.94}{0.03}
        & \resultcell{0.919}{0.016}
        & \resultcell{0.232}{0.103}
        & \resultcell{0.234}{0.154}
        & \secondresultcell{0.960}{0.014}
        & \bestresultcell{0.999}{0.001} \\

        \texttt{Slide}
        & \secondresultcell{0.750}{0.014}
        & \resultcell{0.298}{0.074}
        & \resultcell{0.267}{0.053}
        & \resultcell{0.585}{0.027}
        & \resultcell{0.270}{0.127}
        & \resultcell{0.021}{0.009}
        & \resultcell{0.698}{0.117}
        & \bestresultcell{0.903}{0.017} \\

        \midrule

        \multicolumn{9}{@{}l}{\textbf{HandManipulate}} \\

        \shortstack[l]{\texttt{Block}\\ \texttt{Rot.Z}}
        & \resultcell{0.900}{0.021}
        & \resultcell{0.843}{0.136}
        & \resultcell{0.948}{0.001}
        & \resultcell{0.967187500000000}{0.011932426932523}
        & \resultcell{0.078}{0.007}
        & \resultcell{0.403}{0.064}$^\dagger$
        & \secondresultcell{0.990}{0.004}
        & \bestresultcell{0.994}{0.000} \\

        \shortstack[l]{\texttt{Block}\\ \texttt{Rot.XYZ}}
        & \resultcell{0.295}{0.049}
        & \resultcell{0.562}{0.007}
        & \secondresultcell{0.805}{0.029}
        & \resultcell{0.486874994000000}{0.071594553109857}
        & \resultcell{0.014}{0.009}
        & \resultcell{0.079}{0.028}$^\dagger$
        & \resultcell{0.522}{0.070}
        & \bestresultcell{0.830}{0.013} \\

        \shortstack[l]{\texttt{Egg}\\ \texttt{Rotate}}
        & \resultcell{0.365}{0.361}
        & \secondresultcell{0.952}{0.009}
        & \resultcell{0.896}{0.019}
        & \resultcell{0.903749988500000}{0.008838832643512}
        & \resultcell{0.009}{0.005}
        & \resultcell{0.200}{0.028}$^\dagger$
        & \resultcell{0.678}{0.044}
        & \bestresultcell{0.976}{0.001} \\

        \shortstack[l]{\texttt{Pen}\\ \texttt{Rotate}}
        & \resultcell{0.258}{0.011}
        & \resultcell{0.222}{0.001}
        & \resultcell{0.234}{0.032}
        & \resultcell{0.196250000000000}{0.018561553006147}
        & \resultcell{0.031}{0.005}
        & \bestresultcell{0.537}{0.011}$^\dagger$
        & \resultcell{0.315}{0.049}
        & \secondresultcell{0.329}{0.018} \\

        \midrule

        \multicolumn{9}{@{}l}{\textbf{PointMaze}} \\

        \texttt{U-Maze}
        & \resultcell{0.00}{0.01}
        & \secondresultcell{0.93}{0.04}
        & \resultcell{0.87}{0.06}
        & \resultcell{0.363}{0.032}
        & \resultcell{0.690}{0.071}
        & -
        & \resultcell{0.179}{0.016}
        & \bestresultcell{1.000}{0.000} \\

        \texttt{Medium}
        & \resultcell{0.00}{0.01}
        & \resultcell{0.32}{0.11}
        & \resultcell{0.33}{0.13}
        & \resultcell{0.098}{0.011}
        & \secondresultcell{0.538}{0.095}
        & -
        & \resultcell{0.141}{0.005}
        & \bestresultcell{0.960}{0.002} \\

        \shortstack[l]{\texttt{Medium}\\ \texttt{Diverse-G}}
        & \resultcell{0.00}{0.00}
        & \resultcell{0.13}{0.15}
        & \resultcell{0.15}{0.2}
        & \resultcell{0.133}{0.011}
        & \secondresultcell{0.578}{0.011}
        & -
        & \resultcell{0.090}{0.117}
        & \bestresultcell{0.999}{0.002} \\

        \texttt{Large}
        & \resultcell{0.00}{0.00}
        & \resultcell{0.06}{0.1}
        & \resultcell{0.05}{0.10}
        & \resultcell{0.07}{0.007}
        & \secondresultcell{0.430}{0.085}
        & -
        & \resultcell{0.140}{0.000}
        & \bestresultcell{0.535}{0.022} \\

        \bottomrule
    \end{tabular}
    }

    \caption{
    Final success rates (SRs) on twelve goal-conditioned control tasks. For each run, the final SR is the mean success rate over its last 10 evaluation epochs. Each entry reports the mean $\pm$ standard deviation of these per-run final SRs across four independent seeds. $^\dagger$~marks task--method combinations not evaluated in the original publications and reproduced by us ($-$: not evaluated, as the official QRL implementation does not support the online training required for PointMaze). The best and second-best means, determined from unrounded results, are shown in \textbf{bold} and \underline{underlined}; this formatting does not imply statistical significance.
}
    \label{tab:overall_results}
\end{table*}

\begin{table*}[t]
    \centering
    \small
    \setlength{\tabcolsep}{4pt}
    \renewcommand{\arraystretch}{1.12}

    \begin{tabular}{@{}lcccccccc@{}}
        \toprule
        Task Family
        & HER+DDPG
        & HER-EBP
        & CHER
        & DTGSH
        & CRL
        & QRL
        & TD-InfoNCE
        & \textbf{ARCPO (Ours)} \\
        \midrule

        Fetch (4 tasks)
        & 0.557
        & 0.303
        & 0.498
        & \underline{0.786}
        & 0.209
        & 0.073
        & 0.483
        & \textbf{0.916} \\

        HandManipulate (4 tasks)
        & 0.403
        & 0.528
        & \underline{0.615}
        & 0.507
        & 0.033
        & 0.234$^\dagger$
        & 0.527
        & \textbf{0.651} \\

        PointMaze (4 tasks)
        & 0.001
        & 0.327
        & 0.307
        & 0.159
        & \underline{0.612}
        & -
        & 0.178
        & \textbf{0.799} \\

        \bottomrule
    \end{tabular}

    \caption{
        Average normalized AUC across the four tasks within each task family. Normalized AUC averages the success-rate learning curve over the training horizon and summarizes performance throughout training; higher values are better.
    }
    \label{tab:average_auc}
\end{table*}

\begin{figure*}[t]
    \centering
    \includegraphics[width=\textwidth]
    {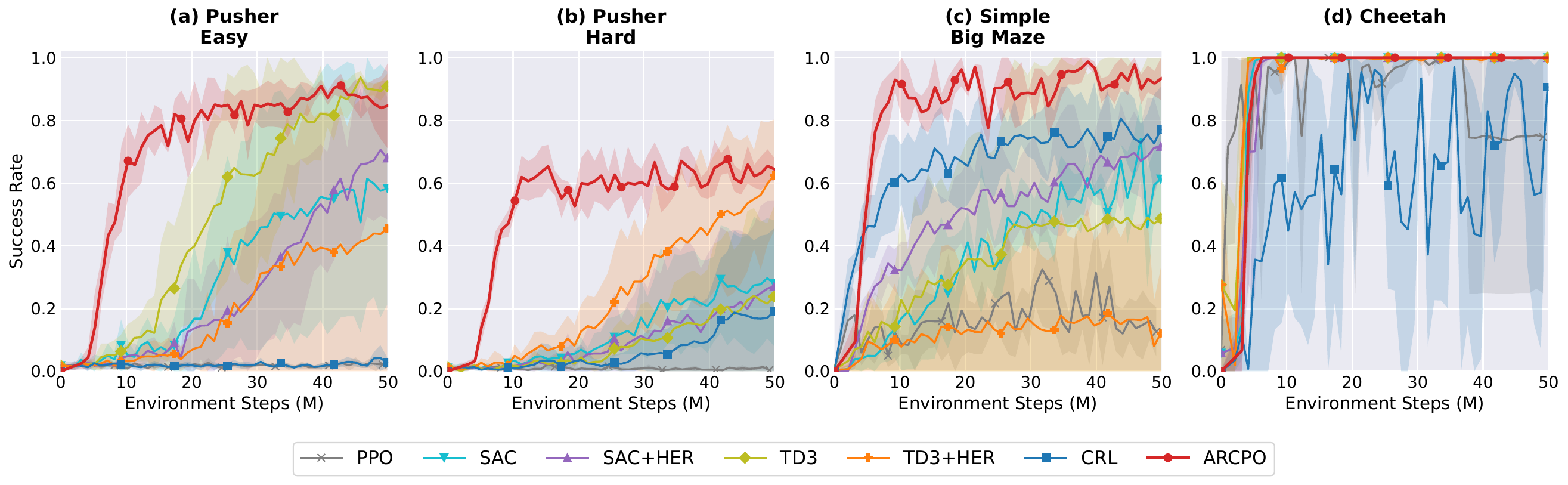}
    \caption{
        Learning curves on the four JaxGCRL tasks over 50M environment steps. Solid lines show the mean evaluation success rate, and shaded regions indicate the sample standard deviation across 4 independent seeds.
    }
    \label{fig:learning_curve}
\end{figure*}

\subsubsection{Bidirectional InfoNCE Objective}

We employ a symmetric bidirectional InfoNCE objective~\cite{oord2018representation, eysenbach2022contrastive} to capture the relative future-goal reachability structure between each current observation--action pair $(\mathbf{o}_{I_b,t_b},\mathbf{a}_{I_b,t_b})$ and its sampled future achieved goal $g_b^{\mathrm{pos}}$. 

We first $\ell_2$-normalize the encoder outputs for each minibatch sample:
\begin{equation}
    \widehat{\mathbf{z}}_b^{\mathrm{sa}}
    =
    \frac{\mathbf{z}_b^{\mathrm{sa}}}
         {\left\|\mathbf{z}_b^{\mathrm{sa}}\right\|_2},
    \qquad
    \widehat{\mathbf{z}}_b^{\mathrm{pos}}
    =
    \frac{\mathbf{z}_b^{\mathrm{pos}}}
         {\left\|\mathbf{z}_b^{\mathrm{pos}}\right\|_2}.
\end{equation}

These normalized representations then define a pairwise logit matrix
$\mathbf{U}=[u_{bj}]\in\mathbb{R}^{B\times B}$, whose entries are
\begin{equation}
    u_{bj}
    =
    \frac{
        \left(\widehat{\mathbf{z}}_b^{\mathrm{sa}}\right)^{\top}
        \widehat{\mathbf{z}}_j^{\mathrm{pos}}
    }{\tau_{\mathrm{NCE}}},
    \qquad
    b,j\in\{1,\ldots,B\},
\end{equation}
where $b$ indexes observation--action queries, $j$ indexes candidate future achieved goals, and $\tau_{\mathrm{NCE}}=0.1$ is the temperature. For each query $b$, the diagonal entry $u_{bb}$ is the matched positive logit, while the off-diagonal entries $u_{bj}$ for $j\neq b$ serve as in-batch negatives.

The same logit matrix is used for both retrieval directions, yielding the following bidirectional InfoNCE loss:
\begin{equation}
\begin{aligned}
    \mathcal{L}_{\mathrm{InfoNCE}}
    =
    -\frac{1}{2B}\sum_{b=1}^{B}
    \Bigg[
    &\log
    \frac{\exp(u_{bb})}
         {\sum_{j=1}^{B}\exp(u_{bj})} \\
    &+
    \log
    \frac{\exp(u_{bb})}
         {\sum_{i=1}^{B}\exp(u_{ib})}
    \Bigg].
\end{aligned}
\end{equation}
The bidirectional objective consists of two cross-entropy terms, one for each retrieval direction. In the forward direction, each observation--action query $(\mathbf{o}_{I_b,t_b}, \mathbf{a}_{I_b,t_b})$ retrieves its matched future achieved goal through a row-wise softmax over $\{u_{bj}\}_{j=1}^{B}$. In the reverse direction, each future achieved-goal query $g_b^{\mathrm{pos}}$ retrieves its matched observation--action pair through a row-wise softmax over row $b$ of $\mathbf{U}^\top$, equivalently the column logits $\{u_{ib}\}_{i=1}^{B}$. Thus, the symmetric objective encourages consistent correspondence between observation--action and future-goal representations in both retrieval directions.

\subsubsection{TD Value Head}

The InfoNCE objective captures relative future-goal reachability, but this signal is not explicitly grounded in the task reward for the current goal. We therefore introduce a TD value head $h_\theta$ to estimate reward-grounded, goal-conditioned action values from the shared observation--action and task-goal representations.

Let $\Theta=(\psi,\omega,\theta)$ denote the critic parameters. For the $b$-th minibatch sample, the predicted action value is:
\begin{equation}
\begin{aligned}
    Q_{\Theta}\!\left(
        \mathbf{o}_{I_b,t_b},
        \mathbf{a}_{I_b,t_b},
        \tilde{g}_b
    \right)
    =
    h_{\theta}\!\left(
        \left[
            \widehat{\mathbf{z}}_b^{\mathrm{sa}};
            \widehat{\mathbf{z}}_b^{\mathrm{g}}
        \right]
    \right),
\end{aligned}
\end{equation}
where $\widehat{\mathbf{z}}_b^{\mathrm{g}}=\mathbf{z}_b^{\mathrm{g}}/\left\|\mathbf{z}_b^{\mathrm{g}}\right\|_2$ is the $\ell_2$-normalized task-goal representation, defined in the same way as $\widehat{\mathbf{z}}_b^{\mathrm{sa}}$.

To construct the one-step TD target, the target actor first selects the action for the next observation under the possibly relabeled task goal:
\begin{equation}
    \mathbf{a}'_b
    =
    \pi_{\bar{\nu}}\!\left(
        \mathbf{o}_{I_b,t_b+1},
        \tilde{g}_b
    \right).
\end{equation}
The corresponding TD target is
\begin{equation}
    y_b
    =
    r_b
    +
    \gamma(1-\delta_b)
    Q_{\bar{\Theta}}\!\left(
        \mathbf{o}_{I_b,t_b+1},
        \mathbf{a}'_b,
        \tilde{g}_b
    \right),
\end{equation}
where \(\delta_b\) is the goal-conditioned terminal indicator. For \texttt{PointMaze}, we set
\(\delta_b=\mathbb{I}[r_b>0.5]\), i.e., \(\delta_b=1\) when the agent reaches the current task goal, and \(0\) otherwise. For the continuing \texttt{Fetch} and \texttt{HandManipulate} tasks, we set \(\delta_b=0\), retaining bootstrapping after goal achievement. $Q_{\bar{\Theta}}$ and $\pi_{\bar{\nu}}$ denote the target critic and target actor. Their parameters are softly updated from the corresponding online networks using Polyak averaging~\cite{li2023statistical,sumiea2024deep}. The TD objective is then defined as
\begin{equation}
    \mathcal{L}_{\mathrm{TD}}
    =
    \frac{1}{B}
    \sum_{b=1}^{B}
    \left[
        Q_{\Theta}\!\left(
            \mathbf{o}_{I_b,t_b},
            \mathbf{a}_{I_b,t_b},
            \tilde{g}_b
        \right)
        -
        \operatorname{sg}(y_b)
    \right]^2,
\end{equation}
where $\operatorname{sg}(\cdot)$ denotes the stop-gradient operation.

Finally, the dual-head critic is optimized using the joint objective
\begin{equation}
    \mathcal{L}_{\mathrm{critic}}
    =
    \alpha_{\mathrm{NCE}}
    \mathcal{L}_{\mathrm{InfoNCE}}
    +
    \mathcal{L}_{\mathrm{TD}},
\end{equation}
where $\alpha_{\mathrm{NCE}}$ controls the contribution of contrastive learning and is set to $1$ by default. Both objectives jointly update the shared encoders, enabling the learned representation to capture future-goal reachability while grounding this structure in reward-based action values.

\subsubsection{TD-Guided Actor Update}

The goal-conditioned actor $\pi_\nu$ selects an action based on the current observation and the possibly relabeled task goal:
\begin{equation}
    \mathbf{a}_b^{\pi}
    =
    \pi_\nu\!\left(
        \mathbf{o}_{I_b,t_b},
        \tilde{g}_b
    \right).
\end{equation}
The actor is optimized to maximize the reward-grounded action value predicted
by the TD head:
\begin{equation}
    \mathcal{L}_{\mathrm{actor}}
    =
    \frac{1}{B}\sum_{b=1}^{B}
    \left[
    -Q_\Theta\!\left(
        \mathbf{o}_{I_b,t_b},
        \mathbf{a}_b^{\pi},
        \tilde{g}_b
    \right)
    +
    \frac{\lambda_{\mathrm{reg}}}{d_a}
    \left\|
        \frac{\mathbf{a}_b^{\pi}}{a_{\max}}
    \right\|_2^2
    \right],
\end{equation}
where $d_a$ is the action dimension, $a_{\max}$ is the action bound, and $\lambda_{\mathrm{reg}}$ controls action regularization. During this update, the critic serves as a differentiable action evaluator, while only the actor parameters $\nu$ are optimized.

\begin{figure}[t]
    \centering
    \includegraphics[width=\columnwidth]
    {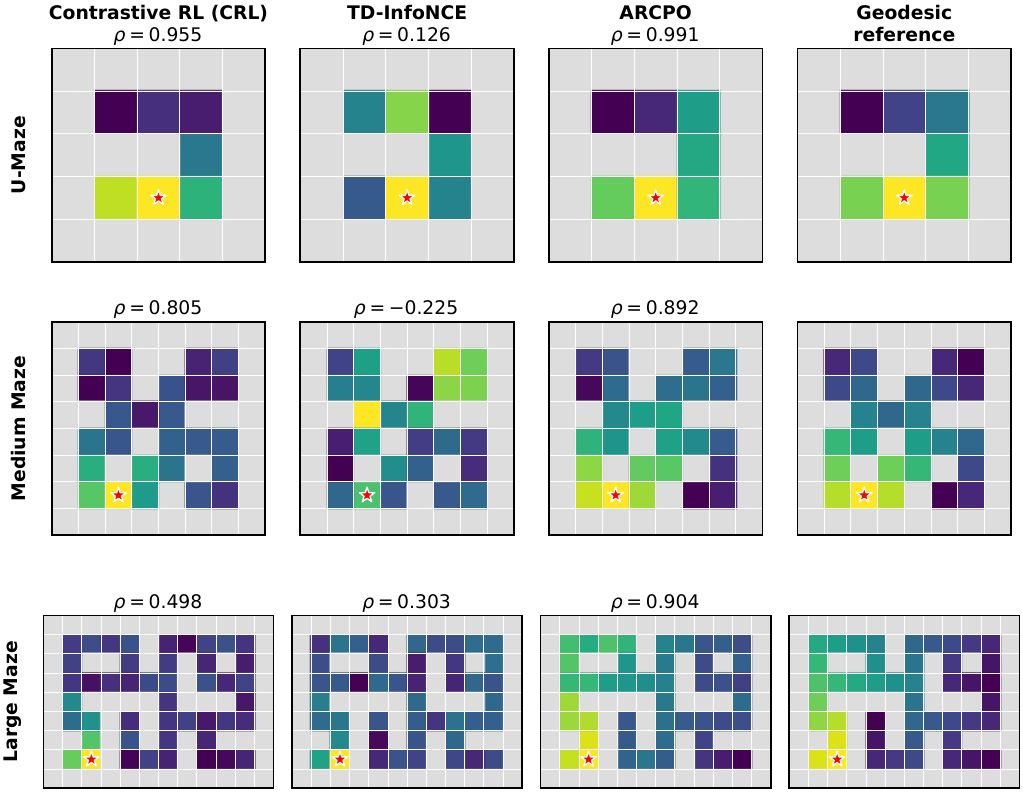}
    \caption{Critic signals across \texttt{PointMaze} scales for a fixed goal (red star). Each method panel shows $S(o,g)$ for an agent initialized at rest at each location, while the last column shows the
    negative geodesic-distance reference $d_{\mathrm{geo}}$. Titles report Spearman rank correlation $\rho$~\cite{spearman1904proof} between the critic signal and the reference, and brighter colors indicate larger values.}
    \label{fig:critic_signal}
\end{figure}

\begin{figure*}[t]
    \centering
    \includegraphics[width=\textwidth]
    {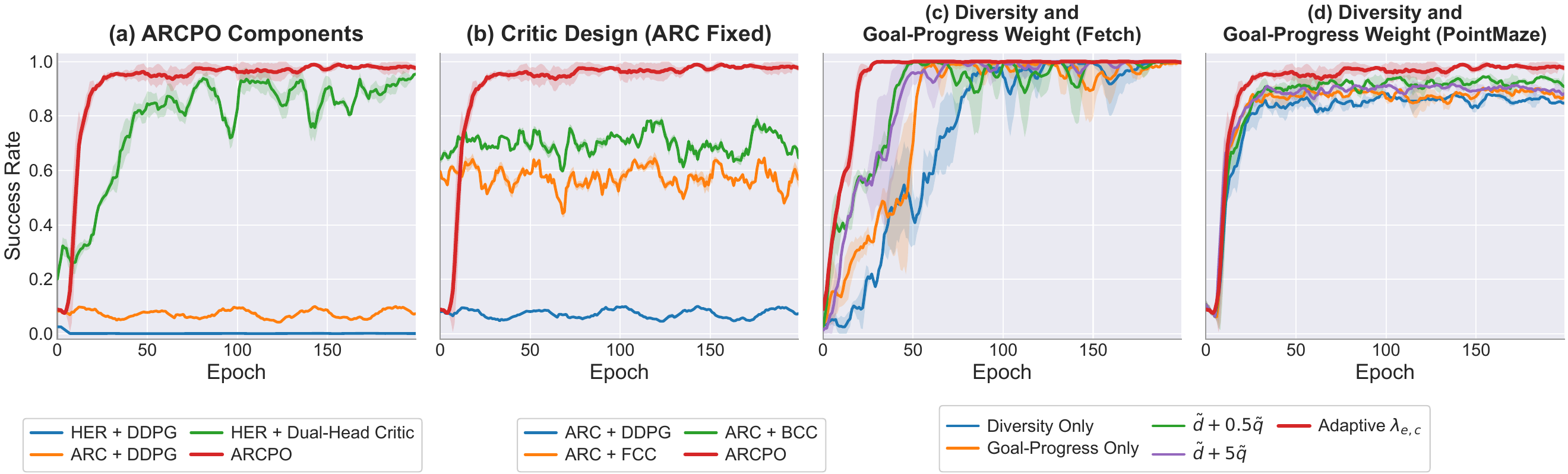}
    \caption{
    Ablation studies. (a) Contributions of the ARCPO components on \texttt{PointMaze-Medium}.  (b) Comparison of critic designs with ARC fixed on \texttt{PointMaze-Medium}. (c,d) Diversity and goal-progress replay weighting on \texttt{FetchPickAndPlace} and \texttt{PointMaze-Medium}, respectively. FCC denotes the Forward Contrastive Critic, which matches each observation--action representation to its paired future achieved-goal representation. BCC denotes the Bidirectional Contrastive Critic.
    }
    \label{fig:ablation}
\end{figure*}

\section{Experiments}
\subsection{Environments}
We consider 16 sparse-reward, goal-conditioned continuous control tasks from Gymnasium-Robotics~\cite{towers2025gymnasiumstandardinterfacereinforcement} (\texttt{Fetch}~\cite{plappert2018multigoal}, \texttt{Hand\allowbreak{}Manipulate}~\cite{melnik2021using}, and \texttt{Point\allowbreak{}Maze}~\cite{fu2020d4rl}) and JaxGCRL~\cite{bortkiewicz2025accelerating}, with binary rewards in $\{-1,0\}$ for \texttt{Fetch} and \texttt{HandManipulate} and in $\{0,1\}$ otherwise. Training details are provided in \textit{Appendix}.

\subsection{Benchmark Results}
\subsubsection{Final Performance and Sample Efficiency}
All methods are evaluated with four random seeds per task. Shared environment and preprocessing settings are held fixed, while method-specific architectures and optimization settings follow their respective implementations (see \textit{Appendix}).

\paragraph{Gymnasium-Robotics.}
We compare ARCPO with replay-oriented baselines, HER+DDPG~\cite{andrychowicz2017hindsight}, HER-EBP~\cite{zhao2018energy}, CHER~\cite{fang2019curriculum}, and DTGSH~\cite{dai2021diversity}, and with critic- and reachability-learning baselines, CRL~\cite{eysenbach2022contrastive}, TD-InfoNCE~\cite{zheng2024contrastive}, and QRL~\cite{wang2023optimal}. As shown in Table~\ref{tab:overall_results}, ARCPO attains the highest mean final success rate on ten of the twelve tasks. The two families of baselines exhibit complementary failure modes. Replay-oriented methods perform well on \texttt{Fetch} and \texttt{HandManipulate} but degrade sharply as maze horizons grow. Conversely, CRL is the strongest baseline on every \texttt{PointMaze} task but remains weak on manipulation. ARCPO is the only method that performs strongly in both regimes. The largest margins appear on the long-horizon mazes, where ARCPO reaches success rates of 96\% on \texttt{Medium} and 54\% on \texttt{Large}, whereas the strongest baseline, CRL, reaches only 54\% and 43\%. Table~\ref{tab:average_auc} further reports the normalized AUC~\cite{patterson2024empirical} averaged within each task family. ARCPO attains the highest value in all three families, indicating faster and more sustained learning; per-task AUCs are reported in the 
\textit{Appendix}.

\paragraph{JaxGCRL.}
We further compare ARCPO with PPO~\cite{schulman2017proximal}, SAC~\cite{haarnoja2018soft}, TD3~\cite{fujimoto2018addressing}, the HER variants of SAC and TD3, and CRL, using the JaxGCRL reference implementations, with all methods trained for 50M environment steps. As shown in Figure~\ref{fig:learning_curve}, ARCPO attains the highest normalized AUC on \texttt{Pusher-Easy}, \texttt{Pusher-Hard}, and \texttt{Simple-Big-Maze}. It also achieves the highest final success rates on \texttt{Simple-Big-Maze} and \texttt{Pusher-Hard}, reaching 94\% and 66\%, respectively. The baselines' final success rates often vary widely across seeds, whereas ARCPO's remain consistently stable. On \texttt{Cheetah}, most methods reach near-perfect success, and ARCPO remains competitive.

\subsubsection{Actor-Guiding Critic Signals}
To examine whether ARCPO learns a spatially informative actor-guiding critic signal, we conduct a fixed-goal analysis across three \texttt{PointMaze} scales and compare it with the critic-based baselines CRL and TD-InfoNCE. As shown in Figure~\ref{fig:critic_signal}, ARCPO exhibits the strongest alignment with the geodesic reference~\cite{dijkstra1959note} at all three maze scales in this fixed-goal analysis. CRL aligns well on the two smaller layouts, but its alignment weakens on \texttt{PointMaze-\allowbreak{}Large}, whereas TD-InfoNCE shows weaker and less consistent alignment throughout. These results indicate that ARCPO learns a critic signal that better captures obstacle-induced geodesic structure, with its advantage over the baselines widening as maze complexity increases.

\subsection{Ablation Study}

Figure~\ref{fig:ablation}(a) supports the complementary roles of the two components: ARC supplies experience suited to the current learning stage, while future-guided policy optimization converts these stage-dependent experiences into informative actor updates, together closing the replay--policy loop. With ARC fixed, Figure~\ref{fig:ablation}(b) shows that reward-only TD learning makes limited progress, whereas FCC and BCC substantially improve learning. The complete dual-head critic performs best by combining bidirectional future-outcome supervision with reward-grounded TD value estimation. Figures~\ref{fig:ablation}(c) and (d) compare adaptive replay weighting with single-criterion and fixed-mixture alternatives. The adaptive scheme performs best or comparably in both domains, suggesting that it can reduce reliance on task-specific tuning of the replay weighting. The \textit{Appendix} extends the component ablation to \texttt{PointMaze-\allowbreak{}Large} and \texttt{Hand\allowbreak{}Block\allowbreak{}RotateXYZ}, where neither component alone matches the complete method on both tasks, and compares success-rate feedback with a predetermined exponential schedule.

\section{Conclusion and Future Work}
In this work, we present ARCPO, a unified framework for online GCRL that couples an adaptive replay curriculum with
future-guided policy optimization. The curriculum balances achieved-goal diversity and relative goal progress, while future-guided policy optimization combines future-goal reachability with reward-grounded TD values to improve policy learning under sparse and delayed rewards. Experiments across 16 tasks have shown that ARCPO improves learning performance in long-horizon, sparse-reward GCRL. Future work could explore principled learned estimates of trajectory utility that capture the contribution of each trajectory to policy improvement, reducing the reliance on hand-crafted replay scores.

\bibliography{aaai2027}

\clearpage
\setcounter{secnumdepth}{1}
\makeatletter
\setlength{\@fptop}{0pt}
\setlength{\@dblfptop}{0pt}
\makeatother
\renewcommand{\topfraction}{0.95}
\renewcommand{\bottomfraction}{0.95}
\renewcommand{\textfraction}{0.02}
\renewcommand{\floatpagefraction}{0.85}
\setcounter{topnumber}{4}
\setcounter{totalnumber}{6}

\appendix

\section{Additional Methodology Details}
\label{sec:additional-methodology}

This section gives an executable description of ARCPO and clarifies the
ordering of its replay, representation-learning, critic, and actor updates. Algorithm~\ref{alg:adaptive-curriculum-replay} describes the adaptive replay curriculum (ARC), including its next-epoch success-rate feedback, and Algorithm~\ref{alg:future-guided-policy-optimization} describes future-guided policy-optimization update.  We use \(B\) exclusively for the
minibatch size and \(N=|\mathcal{B}|\) for the number of trajectories in the current replay buffer.

\subsection{Adaptive Replay Curriculum with Next-Epoch Feedback}

ARC constructs a categorical replay distribution from complementary trajectory-level signals. Diversity represents broad coverage of achieved-goal space, whereas goal progress represents relative movement toward the desired goal. As \(\lambda_{e,c}\) increases, the replay distribution gradually shifts weight from diversity toward goal progress, while the rate of this shift is adapted using recent training-rollout success. The important causal ordering is that the success rate \(s_e\), observed only after epoch \(e\), determines \(\eta_{e+1}\) and therefore cannot alter any replay decision already made in
epoch \(e\).

\begin{samepage}
For a trajectory \(\tau_i\), let
\(\mathbf{x}_{i,t}=\Pi(g^{\mathrm{ac}}_{i,t})\) and
\(\mathbf{y}_i=\Pi(g_i)\).  Its diversity and goal-progress scores are
\begin{equation}
\begin{aligned}
\bar{\mathbf{x}}_i
&=\frac{1}{L_i+1}\sum_{t=0}^{L_i}\mathbf{x}_{i,t},\\
d_i
&=\frac{1}{L_i+1}\sum_{t=0}^{L_i}
\|\mathbf{x}_{i,t}-\bar{\mathbf{x}}_i\|_2^2,\\
\rho_i
&=\frac{\|\mathbf{x}_{i,L_i}-\mathbf{y}_i\|_2}
{\|\mathbf{x}_{i,0}-\mathbf{y}_i\|_2+\epsilon},\\
q_i
&=\exp\!\left[-\frac{\rho_i^2}{2\sigma_{\mathrm{rel}}^2}\right].
\end{aligned}
\label{eq:supp-trajectory-scores}
\end{equation}
\end{samepage}

Algorithm~\ref{alg:adaptive-curriculum-replay} summarizes the complete ARC procedure with next-epoch success-rate feedback.

\begin{algorithm}[tb]
\caption{Adaptive Replay Curriculum with Next-Epoch Success Rate Feedback}
\label{alg:adaptive-curriculum-replay}
\small
\begin{algorithmic}[1]
\Require Replay buffer \(\mathcal{B}_e\); epoch \(e\); \(C\) cycles; updates per cycle \(U\); batch size \(B\); current
\(\lambda_{e,0}\), \(\eta_e\), and success history
\Ensure ARC minibatches and next-epoch state
\(\lambda_{e+1,0},\eta_{e+1}\)
\For{\(c=0,\ldots,C-1\)}
    \State Collect exploratory rollouts with the current actor and append
    them to \(\mathcal{B}_e\)
    \State \(N\gets|\mathcal{B}_e|\)
    \Comment{Number of trajectories currently in the replay buffer}
    \State Compute and cache \((d_i,q_i,L_i)\) for new trajectories
    \State \(\widetilde d_i\gets(d_i+\epsilon)/
    \sum_{j=1}^{N}(d_j+\epsilon)\),
    \(\widetilde q_i\gets(q_i+\epsilon)/
    \sum_{j=1}^{N}(q_j+\epsilon)\)
    \State \(P_{e,c}(\tau_i)\gets
    (\widetilde d_i+\lambda_{e,c}\widetilde q_i)/
    (1+\lambda_{e,c})\)
    \For{\(u=1,\ldots,U\)}
        \For{\(b=1,\ldots,B\)}
            \State \(I_b\sim\operatorname{Categorical}
            \bigl(P_{e,c}(\tau_1),\ldots,P_{e,c}(\tau_N)\bigr)\) with replacement; \(t_b\sim
            \operatorname{Unif}\{0,\ldots,L_{I_b}-1\}\)
        \EndFor
        \State Apply Algorithm~\ref{alg:future-guided-policy-optimization}
        to \(\mathcal{M}=\{(I_b,t_b)\}_{b=1}^{B}\)
    \EndFor
    \State \(\lambda_{e,c+1}\gets
    \min\{\lambda_{\max},
    \lambda_{e,c}\exp(\eta_e/C)\}\)
\EndFor
\State \(\lambda_{e+1,0}\gets\lambda_{e,C}\); observe the training-rollout
success rate \(s_e\)
\State \(\mathcal{S}_e\gets
(s_{\max\{1,e-H+1\}},\ldots,s_e)\)
\State Compute \(\bar{\eta}_e\) from the cold-start and quantile rule in
Equation~\ref{eq:supp-rate-rule}
\State \(\eta_{e+1}\gets
\beta\eta_e+(1-\beta)\bar{\eta}_e\)
\State \Return \(\lambda_{e+1,0},\eta_{e+1}\)
\end{algorithmic}
\end{algorithm}

\begin{algorithm}[tb]
\caption{Future-Guided Policy Optimization (One Gradient Update)}
\label{alg:future-guided-policy-optimization}
\small
\begin{algorithmic}[1]
\Require ARC indices \(\mathcal{M}=\{(I_b,t_b)\}_{b=1}^{B}\);
actor \(\pi_\nu\); critic
\(\Theta=(\psi,\omega,\theta)\); target networks
\(\pi_{\bar{\nu}},Q_{\bar{\Theta}}\); \(p_{\mathrm{HER}}\),
\(\gamma,\tau_{\mathrm{NCE}},\alpha_{\mathrm{NCE}},
\lambda_{\mathrm{reg}},\kappa\)
\Statex \textbf{//Minibatch Construction}
\For{\(b=1,\ldots,B\)}
    \State Retrieve
    \((\mathbf{o}_b,\mathbf{a}_b,\mathbf{o}'_b,g_b)\)
    from \(\tau_{I_b}\) at \(t_b\)
    \State Draw \(H_b\sim\operatorname{Bernoulli}(p_{\mathrm{HER}})\)
    \If{\(H_b=1\)}
        \State Draw \(J_b^{\mathrm{HER}}\) uniformly from valid future
        indices and set
        \(\widetilde g_b\gets g^{\mathrm{ac}}_{I_b,J_b^{\mathrm{HER}}}\)
    \Else
        \State \(\widetilde g_b\gets g_b\)
    \EndIf
    \State Recompute
    \(r_b\gets r(g^{\mathrm{ac}}_{I_b,t_b+1},\widetilde g_b)\)
    \State Independently draw \(K_b\in\{1,\ldots,R_b\}\), where
    \(R_b=L_{I_b}-t_b\), with
    \(\Pr(K_b=k\mid R_b)=
    (1-\gamma)\gamma^{k-1}/(1-\gamma^{R_b})\)
    \State \(g_b^{\mathrm{pos}}\gets
    g^{\mathrm{ac}}_{I_b,t_b+K_b}\)
    \State Compute encoder representations:
    \(\mathbf{z}_b^{\mathrm{sa}}\gets
    f_\psi(\mathbf{o}_b,\mathbf{a}_b)\),
    \(\mathbf{z}_b^{\mathrm{g}}\gets\phi_\omega(\widetilde g_b)\),
    \(\mathbf{z}_b^{\mathrm{pos}}\gets
    \phi_\omega(g_b^{\mathrm{pos}})\)
\EndFor
\State Build the \(B\times B\) logit matrix
\(\mathbf{U}=[u_{bj}]\) and
\(\mathcal{L}_{\mathrm{InfoNCE}}\)
\For{\(b=1,\ldots,B\)}
    \State \(\mathbf{a}'_b\gets
    \pi_{\bar{\nu}}(\mathbf{o}'_b,\widetilde g_b)\)
    \State \(y_b\gets r_b+\gamma(1-\delta_b)
    Q_{\bar{\Theta}}(\mathbf{o}'_b,\mathbf{a}'_b,\widetilde g_b)\)
\EndFor
\State \(\mathcal{L}_{\mathrm{TD}}\gets B^{-1}\sum_b
[Q_\Theta(\mathbf{o}_b,\mathbf{a}_b,\widetilde g_b)
-\operatorname{sg}(y_b)]^2\)
\State \(\mathcal{L}_{\mathrm{critic}}\gets
\alpha_{\mathrm{NCE}}\mathcal{L}_{\mathrm{InfoNCE}}
+\mathcal{L}_{\mathrm{TD}}\)
\Statex \textbf{//Actor and Critic Updates}
\State \(\mathcal{L}_{\mathrm{actor}}\gets
-B^{-1}\sum_bQ_\Theta(
\mathbf{o}_b,\pi_\nu(\mathbf{o}_b,\widetilde g_b),\widetilde g_b)
+\frac{\lambda_{\mathrm{reg}}}{Bd_a}\sum_b
\|\pi_\nu(\mathbf{o}_b,\widetilde g_b)/a_{\max}\|_2^2\)
\State Update \(\nu\) using \(\mathcal{L}_{\mathrm{actor}}\), with critic parameters fixed
\State Update \(\Theta\) using \(\mathcal{L}_{\mathrm{critic}}\)
\State \(\bar{\Theta}\gets
\kappa\bar{\Theta}+(1-\kappa)\Theta\);
\(\bar{\nu}\gets\kappa\bar{\nu}+(1-\kappa)\nu\)
\State \Return updated online and target parameters
\end{algorithmic}
\end{algorithm}

\begin{samepage}
Equation~\ref{eq:supp-rate-rule} defines the target curriculum update rate:
\begin{equation}
\bar{\eta}_e=
\begin{cases}
r_{\mathrm{slow}}\eta_{\mathrm{base}},
& \text{cold start},\\
r_{\mathrm{slow}}\eta_{\mathrm{base}},
& s_e<\theta_e^{\mathrm{low}},\\
r_{\mathrm{mid}}\eta_{\mathrm{base}},
& \theta_e^{\mathrm{low}}\leq s_e\leq\theta_e^{\mathrm{high}},\\
r_{\mathrm{fast}}\eta_{\mathrm{base}},
& s_e>\theta_e^{\mathrm{high}}.
\end{cases}
\label{eq:supp-rate-rule}
\end{equation}
\end{samepage}

Here, \(r_{\mathrm{slow}}\), \(r_{\mathrm{mid}}\), and
\(r_{\mathrm{fast}}\) are dimensionless multipliers of the base
log-growth rate, set to \(0.5\), \(1\), and \(2\), respectively.

\begin{figure}[t]
    \centering
    \includegraphics[width=\columnwidth]
    {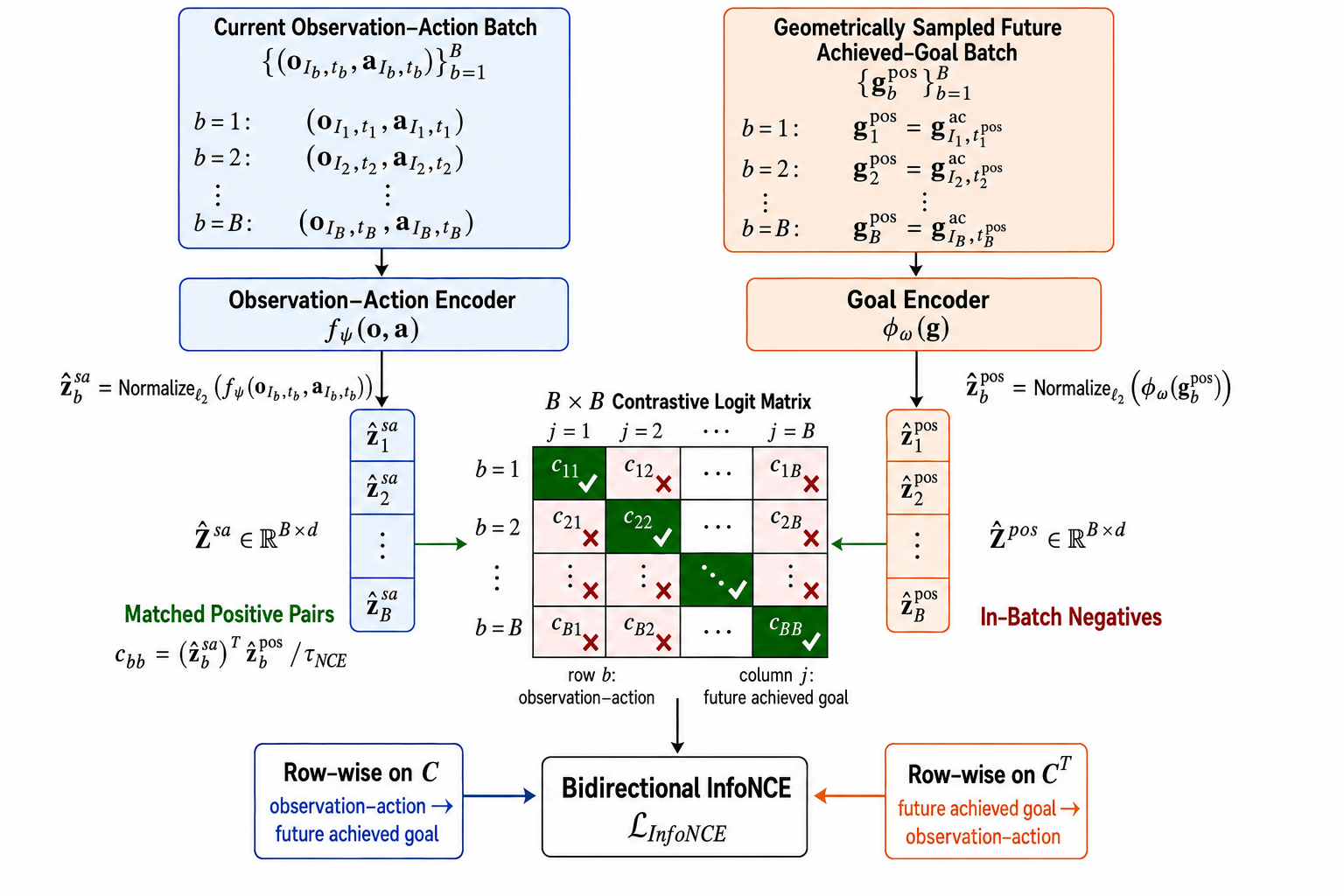}
    \caption{Construction of the bidirectional InfoNCE objective. The two encoders map each observation--action sample $(\mathbf{o}_{I_b,t_b},\mathbf{a}_{I_b,t_b})$ and its geometrically sampled future achieved goal $g_b^{\mathrm{pos}}$ to normalized representations. Their pairwise similarities form a $B\times B$ logit matrix, whose diagonal entries are matched positives and whose off-diagonal entries are treated as in-batch negatives. Row- and column-wise classification objectives define the two contrastive directions.}
    \label{fig:supp-bidirectional-infonce}
\end{figure}

\subsection{Bidirectional InfoNCE and Diagonal Pairing}
As visualized in Figure~\ref{fig:supp-bidirectional-infonce}, bidirectional InfoNCE computes scaled dot-product similarities between each observation--action representation and the future achieved-goal representations, encouraging higher similarity for matched pairs (green diagonal) and lower similarity for mismatched in-batch pairs (red off-diagonal entries).

\subsection{Future-Guided Policy Optimization}
Given ARC-selected transitions with possibly HER-relabeled task goals and independently sampled contrastive positives,
Algorithm~\ref{alg:future-guided-policy-optimization} optimizes the shared encoders with bidirectional InfoNCE and reward-grounded TD learning, updates the actor using only the TD action value, and finally updates the target actor and target critic via Polyak averaging.

The terminal indicator follows the task semantics. For the tasks with rewards in \(\{0,1\}\), namely \texttt{PointMaze} and the four JaxGCRL tasks, we set \(\delta_b=\mathbb{I}[r_b>0.5]\), so reaching the current task goal is treated as terminal and the TD target does not bootstrap beyond it. In the JaxGCRL tasks, an episode does not end when the goal is reached, so this indicator is computed from the possibly relabeled reward \(r_b\) rather than from the environment's episode-end signal; bootstrapping is additionally stopped at the actual end of an episode. For the continuing \texttt{Fetch} and \texttt{HandManipulate} tasks, whose rewards lie in \(\{-1,0\}\), we set \(\delta_b=0\) and keep bootstrapping after goal achievement.  The stop-gradient operator in the TD loss prevents gradients from entering the target networks.  During the actor step, the critic remains a differentiable action evaluator but only the actor parameters \(\nu\) are optimized.

\FloatBarrier

\section{Configuration Details}
\subsection{Gymnasium-Robotics}

Tables~\ref{tab:hyperparameters}--\ref{tab:div_hindsight_hyperparameters} list the
hyperparameter settings for ARCPO, CHER/HER-EBP, CRL, QRL, TD-InfoNCE, and DTGSH,
respectively. CHER and HER-EBP share the same DDPG, HER, network, and training
configuration and are therefore reported together in
Table~\ref{tab:cher_herebp_hyperparameters}.

\setlength{\abovecaptionskip}{3pt}
\setlength{\belowcaptionskip}{0pt}
\begin{table*}[t]
    \centering
    \newcommand{\jaxresult}[2]{\mbox{$#1\mathbin{\pm}#2$}}
    \newcommand{\bestjaxresult}[2]{\mbox{$\mathbf{#1\mathbin{\pm}#2}$}}
    \newcommand{\secondjaxresult}[2]{\mbox{$\underline{#1\mathbin{\pm}#2}$}}
    {%
    \fontsize{7.6}{8.4}\selectfont
    \setlength{\tabcolsep}{0.75mm}
    \renewcommand{\arraystretch}{1.10}
    \begin{tabular}{@{}l*{7}{c}@{}}
        \toprule
        & PPO & SAC & SAC+HER & TD3 & TD3+HER & CRL & \shortstack{\textbf{ARCPO}\\\textbf{(Ours)}} \\
        \midrule
        \multicolumn{8}{@{}l}{\textbf{Final success rate}} \\
        \texttt{Pusher-Easy}
        & \jaxresult{0.023}{0.011}
        & \jaxresult{0.592}{0.383}
        & \jaxresult{0.692}{0.174}
        & \bestjaxresult{0.893}{0.008}
        & \jaxresult{0.435}{0.475}
        & \jaxresult{0.037}{0.021}
        & \secondjaxresult{0.877}{0.053} \\
        \texttt{Pusher-Hard}
        & \jaxresult{0.009}{0.002}
        & \jaxresult{0.290}{0.200}
        & \jaxresult{0.254}{0.259}
        & \jaxresult{0.229}{0.269}
        & \secondjaxresult{0.586}{0.185}
        & \jaxresult{0.184}{0.259}
        & \bestjaxresult{0.658}{0.018} \\
        \texttt{Simple-Big-Maze}
        & \jaxresult{0.127}{0.062}
        & \jaxresult{0.600}{0.121}
        & \jaxresult{0.700}{0.131}
        & \jaxresult{0.461}{0.506}
        & \jaxresult{0.137}{0.248}
        & \secondjaxresult{0.755}{0.111}
        & \bestjaxresult{0.941}{0.031} \\
        \texttt{Cheetah}
        & \jaxresult{0.748}{0.496}
        & \bestjaxresult{1.000}{0.000}
        & \secondjaxresult{0.999}{0.001}
        & \secondjaxresult{0.999}{0.001}
        & \jaxresult{0.999}{0.001}
        & \jaxresult{0.671}{0.246}
        & \bestjaxresult{1.000}{0.000} \\
        \midrule
        \multicolumn{8}{@{}l}{\textbf{Normalized AUC}} \\
        \texttt{Pusher-Easy}
        & \jaxresult{0.019}{0.002}
        & \jaxresult{0.300}{0.213}
        & \jaxresult{0.258}{0.121}
        & \secondjaxresult{0.486}{0.131}
        & \jaxresult{0.198}{0.210}
        & \jaxresult{0.020}{0.002}
        & \bestjaxresult{0.706}{0.033} \\
        \texttt{Pusher-Hard}
        & \jaxresult{0.009}{0.003}
        & \jaxresult{0.127}{0.076}
        & \jaxresult{0.096}{0.121}
        & \jaxresult{0.087}{0.090}
        & \secondjaxresult{0.245}{0.120}
        & \jaxresult{0.060}{0.080}
        & \bestjaxresult{0.528}{0.017} \\
        \texttt{Simple-Big-Maze}
        & \jaxresult{0.166}{0.030}
        & \jaxresult{0.367}{0.060}
        & \jaxresult{0.493}{0.110}
        & \jaxresult{0.340}{0.369}
        & \jaxresult{0.123}{0.221}
        & \secondjaxresult{0.654}{0.095}
        & \bestjaxresult{0.823}{0.014} \\
        \texttt{Cheetah}
        & \jaxresult{0.878}{0.124}
        & \jaxresult{0.932}{0.005}
        & \jaxresult{0.924}{0.029}
        & \bestjaxresult{0.951}{0.022}
        & \secondjaxresult{0.945}{0.012}
        & \jaxresult{0.598}{0.131}
        & \jaxresult{0.924}{0.010} \\
        \bottomrule
    \end{tabular}
    }
    \caption{
    Final success rates (SRs) and normalized AUCs on the four JaxGCRL tasks. For each run, the final SR is the mean success rate over its last 5 of 50 evaluations, and the AUC is the trapezoidal area under the unsmoothed evaluation success-rate curve over the first 50M environment steps, divided by 50M. An evaluation episode counts as successful if the goal is reached at any step. Entries report the mean \(\pm\) sample standard deviation across 4 independent seeds. The best and second-best means, determined from unrounded results, are shown in \textbf{bold} and \underline{underlined}; ties are all marked, and this formatting does not imply statistical significance.
    }
    \label{tab:jax_results}
\end{table*}

\begin{table*}[t]
    \centering
    \newcommand{\aucresult}[2]{%
        \mbox{$#1\mathbin{\pm}#2$}%
    }
    \newcommand{\bestaucresult}[2]{%
        \mbox{$\mathbf{#1\mathbin{\pm}#2}$}%
    }
    \newcommand{\secondaucresult}[2]{%
        \mbox{$\underline{#1\mathbin{\pm}#2}$}%
    }
    {%
    \fontsize{7.6}{8.4}\selectfont
    \setlength{\tabcolsep}{0.6mm}
    \renewcommand{\arraystretch}{1.10}
    \begin{tabular}{@{}l*{8}{c}@{}}
        \toprule
        & HER+DDPG
        & HER-EBP
        & CHER
        & DTGSH
        & CRL
        & QRL
        & TD-InfoNCE
        & \shortstack{\textbf{ARCPO}\\\textbf{(Ours)}} \\
        \midrule

        \multicolumn{9}{@{}l}{\textbf{Fetch}} \\
        \texttt{Reach}
        & \bestaucresult{1.000}{0.000}
        & \secondaucresult{0.999}{0.001}
        & \bestaucresult{1.000}{0.000}
        & \bestaucresult{1.000}{0.000}
        & \aucresult{0.999}{0.002}
        & \aucresult{0.980}{0.020}
        & \aucresult{0.990}{0.014}
        & \bestaucresult{1.000}{0.000} \\

        \texttt{Push}
        & \aucresult{0.688}{0.146}
        & \aucresult{0.489}{0.043}
        & \aucresult{0.591}{0.003}
        & \secondaucresult{0.968}{0.002}
        & \aucresult{0.279}{0.007}
        & \aucresult{0.146}{0.020}
        & \aucresult{0.708}{0.000}
        & \bestaucresult{0.978}{0.005} \\

        \shortstack[l]{\texttt{Pick}\\\texttt{AndPlace}}
        & \aucresult{0.461}{0.007}
        & \aucresult{0.304}{0.031}
        & \aucresult{0.776}{0.031}
        & \secondaucresult{0.883}{0.021}
        & \aucresult{0.144}{0.011}
        & \aucresult{0.052}{0.026}
        & \aucresult{0.466}{0.010}
        & \bestaucresult{0.949}{0.004} \\

        \texttt{Slide}
        & \secondaucresult{0.523}{0.086}
        & \aucresult{0.116}{0.031}
        & \aucresult{0.128}{0.038}
        & \aucresult{0.506}{0.006}
        & \aucresult{0.205}{0.071}
        & \aucresult{0.023}{0.018}
        & \aucresult{0.277}{0.099}
        & \bestaucresult{0.820}{0.003} \\

        \midrule
        \multicolumn{9}{@{}l}{\textbf{HandManipulate}} \\
        \shortstack[l]{\texttt{Block}\\\texttt{Rot. Z}}
        & \aucresult{0.763}{0.014}
        & \aucresult{0.703}{0.091}
        & \aucresult{0.834}{0.009}
        & \aucresult{0.823}{0.017}
        & \aucresult{0.067}{0.007}
        & \aucresult{0.270}{0.040}\({}^{\dagger}\)
        & \secondaucresult{0.858}{0.016}
        & \bestaucresult{0.919}{0.008} \\

        \shortstack[l]{\texttt{Block}\\\texttt{Rot. XYZ}}
        & \aucresult{0.212}{0.019}
        & \aucresult{0.357}{0.014}
        & \bestaucresult{0.603}{0.036}
        & \aucresult{0.306}{0.066}
        & \aucresult{0.012}{0.000}
        & \aucresult{0.063}{0.004}\({}^{\dagger}\)
        & \aucresult{0.374}{0.025}
        & \secondaucresult{0.551}{0.045} \\

        \shortstack[l]{\texttt{Egg}\\\texttt{Rotate}}
        & \aucresult{0.400}{0.105}
        & \bestaucresult{0.855}{0.005}
        & \secondaucresult{0.836}{0.001}
        & \aucresult{0.725}{0.021}
        & \aucresult{0.006}{0.001}
        & \aucresult{0.146}{0.004}\({}^{\dagger}\)
        & \aucresult{0.591}{0.011}
        & \aucresult{0.834}{0.011} \\

        \shortstack[l]{\texttt{Pen}\\\texttt{Rotate}}
        & \aucresult{0.235}{0.023}
        & \aucresult{0.196}{0.008}
        & \aucresult{0.185}{0.027}
        & \aucresult{0.174}{0.002}
        & \aucresult{0.042}{0.013}
        & \bestaucresult{0.456}{0.004}\({}^{\dagger}\)
        & \aucresult{0.284}{0.014}
        & \secondaucresult{0.300}{0.001} \\

        \midrule
     \multicolumn{9}{@{}l}{\textbf{PointMaze}} \\
        \texttt{U-Maze}
        & \aucresult{0.001}{0.000}
        & \aucresult{0.847}{0.023}
        & \aucresult{0.763}{0.041}
        & \aucresult{0.314}{0.007}
        & \secondaucresult{0.706}{0.052}
        & --
        & \aucresult{0.205}{0.027}
        & \bestaucresult{0.948}{0.020} \\
        \texttt{Medium}
        & \aucresult{0.001}{0.000}
        & \aucresult{0.291}{0.100}
        & \aucresult{0.291}{0.114}
        & \aucresult{0.112}{0.010}
        & \secondaucresult{0.561}{0.039}
        & --
        & \aucresult{0.209}{0.010}
        & \bestaucresult{0.903}{0.015} \\
        \shortstack[l]{\texttt{Medium}\\\texttt{Diverse-G}}
        & \aucresult{0.000}{0.000}
        & \aucresult{0.118}{0.136}
        & \aucresult{0.132}{0.176}
        & \aucresult{0.151}{0.008}
        & \secondaucresult{0.715}{0.028}
        & --
        & \aucresult{0.132}{0.022}
        & \bestaucresult{0.848}{0.081} \\
        \texttt{Large}
        & \aucresult{0.001}{0.000}
        & \aucresult{0.055}{0.091}
        & \aucresult{0.044}{0.088}
        & \aucresult{0.060}{0.001}
        & \secondaucresult{0.464}{0.017}
        & --
        & \aucresult{0.164}{0.009}
        & \bestaucresult{0.515}{0.016} \\
        \bottomrule
    \end{tabular}
    }
    \caption{
    Per-task normalized AUC over 200 training epochs. For each run, AUC is the
    trapezoidal area under the unsmoothed evaluation success-rate curve over epochs 0--199, divided by 199. Entries report the mean \(\pm\) sample standard deviation across the 4 independent runs; $^\dagger$marks task--method combinations that were not evaluated in the original publication, and ``--'' denotes an inapplicable setting. Best and second-best results are determined from the unrounded means and shown in \textbf{bold} and \underline{underlined}, respectively.
    }
    \label{tab:complete_auc}
\end{table*}
\begin{table}[!tp]
\centering
\footnotesize
\setlength{\tabcolsep}{6pt}
\renewcommand{\arraystretch}{1.0}
\begin{tabularx}{\columnwidth}{@{}Xr@{}}
\toprule
\textbf{Hyperparameter} & \textbf{Value} \\
\midrule
\multicolumn{2}{@{}l}{\textit{Environment and Training Settings}} \\
Number of training epochs
    & 200 \\
Number of cycles per epoch $C$
    & 50 \\
Number of updates per cycle
    & 40 \\
Number of MPI workers
    & 8 \\
Rollouts per MPI worker
    & 2 \\
Number of test rollouts
    & 10 \\
Discount factor $\gamma$
    & 0.98 \\
\midrule
\multicolumn{2}{@{}l}{\textit{Replay Buffer and HER Settings}} \\
Replay strategy
    & \texttt{future} \\
Replay-buffer capacity
    & $10^{6}$ \\
Minibatch size
    & 256 \\
HER replay ratio
    & 4 \\
HER relabeling probability
    & 0.8 \\
Observation clipping threshold
    & 200 \\
Normalized-input clipping
    & 5 \\
\midrule
\multicolumn{2}{@{}l}{\textit{Adaptive Replay Curriculum Settings}} \\
Initial / maximum weight $\lambda_0$ / $\lambda_{\max}$
    & 0.1 / 5 \\
Base log-growth rate $\eta_{\mathrm{base}}$
    & $\ln(\lambda_{\max}/\lambda_0)/150\approx0.026$ \\
Smoothing factor $\beta$
    & 0.7 \\
History length $H$ / minimum length $m$
    & 50 / 5 \\
Cold-start success threshold $\epsilon_s$
    & $10^{-6}$ \\
Quantile thresholds
    & $Q_{0.33}$ / $Q_{0.66}$ \\
Rate multipliers $r_{\mathrm{slow}}$ / $r_{\mathrm{mid}}$ / $r_{\mathrm{fast}}$
    & 0.5 / 1 / 2 \\
Goal-progress bandwidth $\sigma_{\mathrm{rel}}$
    & 0.5 \\
Score constant $\epsilon$
    & $10^{-8}$ \\
\midrule
\multicolumn{2}{@{}l}{\textit{Network Architecture Settings}} \\
Actor hidden layers
    & $3\times256$ \\
Observation--action encoder hidden layers
    & $3\times256$ \\
Goal encoder hidden layers
    & $2\times256$ \\
TD value-head hidden layers
    & $2\times256$ \\
Representation dimension $d$
    & 64 \\
Hidden-layer activation
    & ReLU \\
Actor output activation
    & $\tanh$ \\
\midrule
\multicolumn{2}{@{}l}{\textit{Optimization Settings}} \\
Optimizer
    & Adam \\
Actor learning rate
    & $1\times10^{-3}$ \\
Critic learning rate
    & $1\times10^{-3}$ \\
InfoNCE temperature $\tau_{\mathrm{NCE}}$
    & 0.1 \\
InfoNCE loss weight $\alpha_{\mathrm{NCE}}$
    & 1.0 \\
Normalized-action penalty $\lambda_{\mathrm{reg}}$
    & 0.1 \\
Polyak coefficient $\kappa$
    & 0.95 \\
Gaussian action noise / random-action prob.
    & 0.2 / 0.3 \\
\bottomrule
\end{tabularx}
\caption{Hyperparameter settings for ARCPO on Gymnasium-Robotics.}
\label{tab:hyperparameters}
\end{table}

\begin{table}[t]
\centering
\footnotesize
\setlength{\tabcolsep}{6pt}
\renewcommand{\arraystretch}{1.0}
\begin{tabular}{@{}lr@{}}
\toprule
\textbf{Hyperparameter} & \textbf{Value} \\
\midrule
\multicolumn{2}{@{}l}{\textit{Environment and Training Settings}} \\
Number of training epochs
    & 200 \\
Number of cycles per epoch
    & 50 \\
Number of updates per cycle
    & 40 \\
Model-saving interval
    & 0 (final only) \\
Number of workers
    & 4 \\
Rollouts per MPI worker
    & 4 \\
Number of test rollouts
    & 10 \\
\midrule
\multicolumn{2}{@{}l}{\textit{Replay Buffer and HER Settings}} \\
Replay strategy
    & \texttt{future} \\
Replay-buffer capacity
    & $10^{6}$ \\
Minibatch size
    & 256 \\
HER replay ratio
    & 4 \\
HER relabeling probability
    & 0.8 \\
Observation clipping threshold
    & 200 \\
Normalized-input clipping
    & 5 \\
\midrule
\multicolumn{2}{@{}l}{\textit{CHER-Specific Replay Settings}} \\
Candidate minibatch size
    & 128 \\
Selected minibatch size
    & 64 \\
Initial curriculum coefficient
    & 1 \\
Curriculum coefficient
    & $(1+10^{-4})^{s}$ \\
\midrule
\multicolumn{2}{@{}l}{\textit{Network and Optimization Settings}} \\
Actor learning rate
    & $1\times10^{-3}$ \\
Critic learning rate
    & $1\times10^{-3}$ \\
Polyak coefficient
    & 0.95 \\
CUDA acceleration
    & \texttt{False} \\
\midrule
\multicolumn{2}{@{}l}{\textit{HER-EBP-Specific Replay Settings}} \\
Prioritization strategy
    & \texttt{energy} \\
Energy temperature
    & 1 \\
Potential-energy weight
    & 1 \\
Linear-energy weight
    & 1 \\
Rotational-energy weight
    & 1 \\
Energy clipping threshold
    & 999 \\
\bottomrule
\end{tabular}
\caption{Hyperparameter settings for CHER and HER-EBP.
The two methods share the same DDPG, HER, network, and
training configurations.}
\label{tab:cher_herebp_hyperparameters}
\end{table}

\begin{table}[!t]
\centering
\footnotesize
\setlength{\tabcolsep}{6pt}
\renewcommand{\arraystretch}{1.0}
\begin{tabular}{@{}lr@{}}
\toprule
\textbf{Hyperparameter} & \textbf{Value} \\
\midrule
\multicolumn{2}{@{}l}{\textit{Environment and Training Settings}} \\
Number of training epochs
    & 200 \\
Number of cycles per epoch
    & 50 \\
Number of updates per cycle
    & 40 \\
Model-saving interval
    & 5 \\
Number of workers
    & 4 \\
Rollouts per MPI worker
    & 4 \\
Number of test rollouts
    & 10 \\
\midrule
\multicolumn{2}{@{}l}{\textit{Replay Buffer and HER Settings}} \\
Replay strategy
    & \texttt{future} \\
Replay-buffer capacity
    & $10^{6}$ \\
Minibatch size
    & 256 \\
HER replay ratio
    & 4 \\
Observation clipping threshold
    & 200 \\
\midrule
\multicolumn{2}{@{}l}{\textit{Network and Optimization Settings}} \\
Actor learning rate
    & $1\times10^{-3}$ \\
Critic learning rate
    & $1\times10^{-3}$ \\
InfoNCE loss weight
    & 1.0 \\
Polyak coefficient
    & 0.95 \\
Gradient cosine interval
    & 500 \\
Detach TD representation trunk
    & \texttt{True} \\
CUDA acceleration
    & \texttt{False} \\
\bottomrule
\end{tabular}
\caption{Hyperparameter settings for CRL.}
\label{tab:crl_hyperparameters}
\end{table}

\begin{table}[t]
\centering
\footnotesize
\setlength{\tabcolsep}{6pt}
\renewcommand{\arraystretch}{1.0}
\begin{tabular}{@{}lr@{}}
\toprule
\textbf{Hyperparameter} & \textbf{Value} \\
\midrule
\multicolumn{2}{@{}l}{\textit{Environment and Training Settings}} \\
Total environment steps
    & $2\times10^{6}$ \\
Number of workers
    & 4 \\
Episode horizon
    & 100 \\
Rollouts per training cycle
    & 10 \\
Optimizer iterations per cycle
    & 500 \\
Total optimizer iterations
    & 990,500 \\
Minibatch size
    & 256 \\
Random prefill episodes
    & 200 \\
Random prefill steps
    & 20,000 \\
Evaluation interval
    & 10,000 steps \\
Number of test rollouts
    & 50 \\
Model-saving interval
    & 50,000 steps \\
\midrule
\multicolumn{2}{@{}l}{\textit{Replay and Goal-Sampling Settings}} \\
Replay strategy
    & Uniform \\
Initial replay-buffer capacity
    & $10^{6}$ \\
Replay-capacity increment
    & $5\times10^{5}$ \\
Final replay-buffer capacity
    & $2\times10^{6}$ \\
Future-goal construction
    & Random/Future \\
Future-state goal inclusion
    & \texttt{True} \\
Future-observation discount
    & 0.99 \\
\midrule
\multicolumn{2}{@{}l}{\textit{Network and Optimization Settings}} \\
Actor learning rate
    & $3\times10^{-5}$ \\
Critic learning rate
    & $1\times10^{-4}$ \\
Number of critics
    & 2 \\
Latent dimension
    & 128 \\
Projector architecture
    & $[512]$ \\
IQE embedding dimension
    & 2048 \\
Number of IQE components
    & 64 \\
Latent-dynamics architecture
    & $[512,512]$ \\
CUDA acceleration
    & \texttt{True} \\
\midrule
\multicolumn{2}{@{}l}{\textit{QRL-Specific Loss Settings}} \\
Global softplus temperature
    & 0.1 \\
Global softplus offset
    & 15 \\
Local loss threshold
    & 0.25 \\
Step cost
    & 1 \\
Initial Lagrange multiplier
    & 0.01 \\
Latent-dynamics loss weight
    & 0.1 \\
Adaptive entropy regularization
    & \texttt{True} \\
Entropy learning rate
    & $3\times10^{-4}$ \\
Lagrange learning rate
    & $1\times10^{-2}$ \\
Behavior-cloning weight
    & 0 \\
\bottomrule
\end{tabular}
\caption{Hyperparameter settings for QRL.}
\label{tab:qrl_hyperparameters}
\end{table}

\begin{table}[t]
\centering
\footnotesize
\renewcommand{\arraystretch}{0.96}
\begin{tabular}{@{}l@{\hspace{10pt}}r@{}}
\toprule
\textbf{Hyperparameter} & \textbf{Value} \\
\midrule
\multicolumn{2}{@{}l}{\textit{Environment and Training Settings}} \\
Number of training epochs
    & 200 \\
Number of cycles per epoch
    & 50 \\
Number of updates per cycle
    & 40 \\
Model-saving interval
    & 1 \\
Number of MPI workers
    & 4 \\
Rollouts per MPI worker
    & 4 \\
Number of test rollouts
    & 10 \\
\midrule
\multicolumn{2}{@{}l}{\textit{Replay and Normalization Settings}} \\
Replay strategy
    & Uniform \\
Replay-buffer capacity
    & $10^{6}$ \\
Minibatch size
    & 256 \\
HER relabeling
    & None \\
Goal-sampling strategy
    & Random in-batch \\
Random-goal proportion
    & 1.0 \\
Observation clipping threshold
    & 200 \\
Normalized-input clipping
    & 5 \\
Normalizer epsilon
    & 0.01 \\
\midrule
\multicolumn{2}{@{}l}{\textit{Exploration and RL Settings}} \\
Exploration policy
    & Tanh-Gaussian \\
Additional action noise
    & None \\
Random-action probability
    & 0 \\
Discount factor
    & 0.99 \\
Minimum actor standard deviation
    & $1\times10^{-6}$ \\
Target soft-update rate
    & 0.005 \\
Polyak coefficient
    & 0.995 \\
\midrule
\multicolumn{2}{@{}l}{\textit{Network and Optimization Settings}} \\
Actor learning rate
    & $5\times10^{-5}$ \\
Critic learning rate
    & $3\times10^{-4}$ \\
Representation dimension
    & 16 \\
Representation normalization
    & \texttt{True} \\
Representation temperature
    & 1.0 \\
Twin critics
    & \texttt{True} \\
CUDA acceleration
    & \texttt{False} \\
\bottomrule
\end{tabular}
\caption{Hyperparameter settings for TD-InfoNCE.}
\label{tab:td_infonce_hyperparameters}
\end{table}

\begin{table}[t]
\centering
\footnotesize
\setlength{\tabcolsep}{6pt}
\renewcommand{\arraystretch}{1.0}
\begin{tabular}{@{}lr@{}}
\toprule
\textbf{Hyperparameter} & \textbf{Value} \\
\midrule
\multicolumn{2}{@{}l}{\textit{Environment and Training Settings}} \\
Number of training epochs
    & 200 \\
Number of cycles per epoch
    & 50 \\
Number of updates per cycle
    & 40 \\
Number of MPI workers
    & 4 \\
Rollouts per MPI worker
    & 4 \\
Number of test-rollout batches
    & 10 \\
Episode horizon $T$
    & 100 \\
Model-saving interval
    & 0 (best/latest only) \\
\midrule
\multicolumn{2}{@{}l}{\textit{Replay Buffer and HER Settings}} \\
Trajectory prioritization
    & \texttt{diversity} \\
Replay strategy
    & \texttt{future} \\
Replay-buffer capacity
    & $10^{6}$ transitions \\
Minibatch size
    & 256 \\
HER replay ratio $k$
    & 4 \\
HER relabeling probability
    & 0.8 \\
Observation clipping threshold
    & 200 \\
Relative goals
    & \texttt{False} \\
\midrule
\multicolumn{2}{@{}l}{\textit{Diversity and k-DPP Settings}} \\
Use k-DPP goal selection
    & \texttt{True} \\
k-DPP candidate subset size
    & 100 \\
RBF-kernel bandwidth $\sigma$
    & 0.1 \\
Trajectory-diversity clipping
    & 999 \\
Goal features used by k-DPP
    & rotation components \\
\midrule
\multicolumn{2}{@{}l}{\textit{Network and Optimization Settings}} \\
Actor learning rate
    & $1\times10^{-3}$ \\
Critic learning rate
    & $1\times10^{-3}$ \\
Discount factor $\gamma$
    & 0.99 \\
Polyak coefficient
    & 0.95 \\
Action $L_2$ coefficient
    & 1.0 \\
Random-action probability
    & 0.3 \\
Action-noise scale
    & 0.2 \\
Normalization epsilon
    & 0.01 \\
Normalization clipping
    & 5 \\
Target network during evaluation
    & \texttt{False} \\
\bottomrule
\end{tabular}
\caption{Hyperparameter settings for DTGSH.}
\label{tab:div_hindsight_hyperparameters}
\end{table}

\subsection{JaxGCRL}
Tables~\ref{tab:jax_shared_hyperparameters} and~\ref{tab:jax_method_hyperparameters} list the settings for the four JaxGCRL tasks. All methods share the training, evaluation, and replay settings in Table~\ref{tab:jax_shared_hyperparameters}; beyond these, each baseline keeps the default hyperparameters of its JaxGCRL reference implementation. ARCPO uses the same ARC rule and critic objectives as on Gymnasium-Robotics (Table~\ref{tab:hyperparameters}), with the JaxGCRL-specific values listed in Table~\ref{tab:jax_method_hyperparameters}; an epoch here corresponds to one of the 50 evaluation intervals. Because the JaxGCRL replay buffer returns windows of consecutive steps rather than whole trajectories, ARC scores and samples the complete episodes contained in each sampled batch of windows, each twice the episode length, so the score normalization is taken over this candidate pool rather than over the full replay buffer.

\begin{table}[t]
\centering
\footnotesize
\setlength{\tabcolsep}{6pt}
\renewcommand{\arraystretch}{1.0}
\begin{tabularx}{\columnwidth}{@{}Xr@{}}
\toprule
\textbf{Hyperparameter} & \textbf{Value} \\
\midrule
\multicolumn{2}{@{}l}{\textit{Environment and Training Settings (all methods)}} \\
Total environment steps
    & $5\times10^{7}$ \\
Episode length
    & 1001 \\
Parallel training environments
    & 1024 (PPO: 512) \\
Number of evaluations
    & 50 \\
Evaluation environments
    & 256 \\
Discount factor $\gamma$
    & 0.99 \\
Number of seeds
    & 4 \\
\midrule
\multicolumn{2}{@{}l}{\textit{Off-Policy Settings (ARCPO, CRL, SAC, TD3)}} \\
Minibatch size
    & 256 \\
Unroll length per environment
    & 62 \\
Replay-buffer capacity per environment
    & $10^{4}$ \\
Warm-up steps per environment
    & 2100 (ARCPO), 1000 \\
Training-step multiplier
    & 1 \\
Hidden layers
    & $2\times256$ \\
Hidden-layer activation
    & Swish (ARCPO, CRL), ReLU \\
Optimizer
    & Adam \\
\bottomrule
\end{tabularx}
\caption{Settings shared by all methods on the JaxGCRL tasks.}
\label{tab:jax_shared_hyperparameters}
\end{table}

\begin{table}[t]
\centering
\footnotesize
\setlength{\tabcolsep}{6pt}
\renewcommand{\arraystretch}{1.0}
\begin{tabularx}{\columnwidth}{@{}Xr@{}}
\toprule
\textbf{Hyperparameter} & \textbf{Value} \\
\midrule
\multicolumn{2}{@{}l}{\textit{ARCPO}} \\
Actor / critic learning rate
    & $6\times10^{-4}$ / $3\times10^{-4}$ \\
InfoNCE temperature $\tau_{\mathrm{NCE}}$
    & 0.1 \\
InfoNCE loss weight $\alpha_{\mathrm{NCE}}$
    & 1.0 \\
Normalized-action penalty $\lambda_{\mathrm{reg}}$
    & 0.1 \\
Polyak coefficient $\kappa$
    & 0.95 \\
Representation dimension $d$
    & 64 \\
Gaussian action noise / random-action prob.
    & 0.2 / 0.3 \\
HER relabeling probability
    & 0.8 \\
Initial / maximum weight $\lambda_0$ / $\lambda_{\max}$
    & 0.1 / 5 \\
Epochs to reach $\lambda_{\max}$ at $\eta_{\mathrm{base}}$
    & 38 of 50 \\
Base log-growth rate $\eta_{\mathrm{base}}$
    & $\ln(\lambda_{\max}/\lambda_0)/38\approx0.103$ \\
Smoothing factor $\beta$
    & 0.7 \\
Other ARC settings
    & as in Table~\ref{tab:hyperparameters} \\
\midrule
\multicolumn{2}{@{}l}{\textit{CRL}} \\
Actor / critic / entropy learning rate
    & $3\times10^{-4}$ \\
Contrastive objective
    & forward InfoNCE \\
Energy function
    & $-\|\phi(s,a)-\psi(g)\|_2$ \\
Logsumexp penalty coefficient
    & 0.1 \\
Representation dimension
    & 64 \\
\midrule
\multicolumn{2}{@{}l}{\textit{SAC and SAC+HER}} \\
Learning rate
    & $1\times10^{-4}$ \\
Target smoothing coefficient
    & 0.005 \\
\midrule
\multicolumn{2}{@{}l}{\textit{TD3 and TD3+HER}} \\
Learning rate
    & $3\times10^{-4}$ \\
Target smoothing coefficient
    & 0.005 \\
Policy delay
    & 2 \\
Exploration noise
    & 0.4 \\
Target-policy smoothing noise / clip
    & 0.2 / 0.5 \\
\midrule
\multicolumn{2}{@{}l}{\textit{PPO}} \\
Learning rate
    & $1\times10^{-4}$ \\
Entropy coefficient
    & $1\times10^{-4}$ \\
Unroll length
    & 10 \\
Minibatch size / number of minibatches
    & 32 / 16 \\
Updates per batch
    & 2 \\
Clipping $\epsilon$
    & 0.3 \\
GAE $\lambda$
    & 0.95 \\
Policy / value hidden layers
    & $4\times32$ / $5\times256$ \\
\bottomrule
\end{tabularx}
\caption{Method-specific hyperparameters on the JaxGCRL tasks.}
\label{tab:jax_method_hyperparameters}
\end{table}

\FloatBarrier

\section{Additional Experimental Details}
\subsection{Environment Details}
We evaluate twelve sparse-reward, goal-conditioned continuous-control tasks from the \texttt{Fetch}, \texttt{HandManipulate}, and \texttt{PointMaze} environment families of Gymnasium-Robotics, and four tasks from JaxGCRL: \texttt{Pusher-Easy}, \texttt{Pusher-Hard}, \texttt{Simple-Big-Maze}, and \texttt{Cheetah}. Details of all sixteen environments are provided below.

\paragraph{Fetch Manipulation.}
The Fetch environments are based on the 7-DoF Fetch Mobile Manipulator arm, with a two-fingered parallel gripper attached to it. Rather than commanding these joints directly, the policy
outputs a four-dimensional action consisting of three Cartesian end-effector displacements and one shared command for opening or closing the gripper.

\begin{itemize}
    \item \texttt{FetchReach}: The robot moves its end effector to a desired
    three-dimensional target position.

    \item \texttt{FetchPush}: The robot pushes a box across the table until it
    reaches a desired target position.

    \item \texttt{FetchPickAndPlace}: The robot grasps a box and moves it to a
    desired position on or above the table.

    \item \texttt{FetchSlide}: The robot strikes a puck so that it slides
    across a long table and comes to rest near a distant target position.
\end{itemize}

\paragraph{Dexterous-Hand Manipulation.}
The HandManipulate environments use the anthropomorphic Shadow Dexterous Hand, which has 24 joint degrees of freedom. Twenty joints are independently actuated, whereas the remaining four distal finger joints are coupled to other finger joints. Specifically, the independently controlled joints comprise two wrist joints and 18 finger joints, producing a 20-dimensional action space of normalized joint-position commands.

\begin{itemize}
    \item \texttt{HandManipulateBlockRotateZ}: The hand rotates a block to a target orientation about its vertical \(z\)-axis.

    \item \texttt{HandManipulateBlockRotateXYZ}: The hand rotates a block to an arbitrary target orientation involving all three rotational axes.

    \item \texttt{HandManipulateEggRotate}: The hand rotates an egg-shaped object to an arbitrary target orientation while retaining the object in its palm.

    \item \texttt{HandManipulatePenRotate}: The hand rotates a pen-shaped object to an arbitrary target orientation while retaining the object in its palm.
\end{itemize}

\paragraph{Point-Maze Navigation.}
The PointMaze environments use a two-degree-of-freedom, force-controlled point agent. The agent has two translational slide joints along the Cartesian \(x\)- and \(y\)-axes, and its two-dimensional
action specifies the force applied along these axes.

\begin{itemize}
    \item \texttt{PointMaze-UMaze}: The point agent navigates through a compact U-shaped corridor to reach a desired target position.

    \item \texttt{PointMaze-Medium}: The point agent navigates through a larger maze containing multiple corridors and turns to reach a desired target position.

    \item \texttt{PointMaze-Medium-Diverse-G}: The point agent starts from a fixed reset region, while the target is sampled from several designated goal regions in the medium maze.

    \item \texttt{PointMaze-Large}: The point agent navigates through the largest and most topologically complex maze to reach a desired target position.
\end{itemize}

\paragraph{JaxGCRL Tasks.}
The four JaxGCRL tasks use an episode length of 1001 steps. In each task, the achieved goal is a subset of the state, and an episode does not end when the goal is reached. ARCPO, SAC+HER, and TD3+HER compute the reward from the possibly relabeled goal: \(1\) when the achieved goal lies within a task-specific distance threshold of that goal and \(0\) otherwise. PPO, SAC, and TD3 use the reward returned by the environment, following the JaxGCRL reference implementation. This is the same binary reward in the two Pusher tasks and \texttt{Cheetah}, and a dense reward based on the negative distance to the goal in \texttt{Simple-Big-Maze}. CRL does not use rewards.

\begin{itemize}
    \item \texttt{Pusher-Easy}: A 7-DoF robot arm, controlled through a seven-dimensional action, pushes a movable object on a table to a desired three-dimensional target position. The achieved goal is the object position, and the goal is reached when the object is within \(0.1\) of the target. The target is sampled from a small region next to the region in which the object starts.

    \item \texttt{Pusher-Hard}: The arm, object, and success threshold are the same as in \texttt{Pusher-Easy}, but the target is sampled from a region roughly eight times larger, so the object must be pushed over longer distances and in more varied directions.

    \item \texttt{Simple-Big-Maze}: A force-controlled point agent with a two-dimensional action navigates an \(8\times8\) grid maze. The agent starts from a fixed reset cell, and the target is sampled from the designated goal cells. The achieved goal is the agent's planar position, and the goal is reached when the agent is within \(0.5\) of the target.

    \item \texttt{Cheetah}: A planar half-cheetah with a six-dimensional action moves forward to a target position on the \(x\)-axis, located at a distance of \(5\) from the origin. The achieved goal is the \(x\)-position of the cheetah, and the goal is reached when it is within \(0.5\) of the target.
\end{itemize}

\subsection{Complete Results}
Table~\ref{tab:jax_results} reports the final success rates and normalized AUCs on the four JaxGCRL tasks, complementing the learning curves in Figure~\ref{fig:learning_curve}. Table~\ref{tab:complete_auc} reports the per-task normalized AUCs on the twelve Gymnasium-Robotics tasks, complementing the task-family averages reported in Table~\ref{tab:average_auc}.

\begin{figure*}[t]
    \centering
    \includegraphics[width=\textwidth]
    {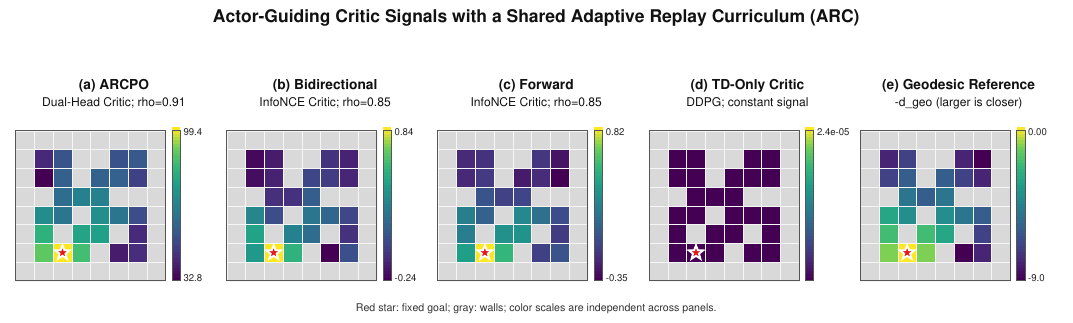}
    \caption{
    Actor-guiding critic signals on \texttt{PointMaze-Medium} with a shared
    adaptive replay curriculum. The red star denotes the fixed goal and gray
    cells denote walls. Brighter colors correspond to larger critic signals
    within each panel.
    }
    \label{fig:shared_arc_critic_signals}
\end{figure*}

\begin{figure}[t]
    \centering
    \includegraphics[width=\columnwidth]
    {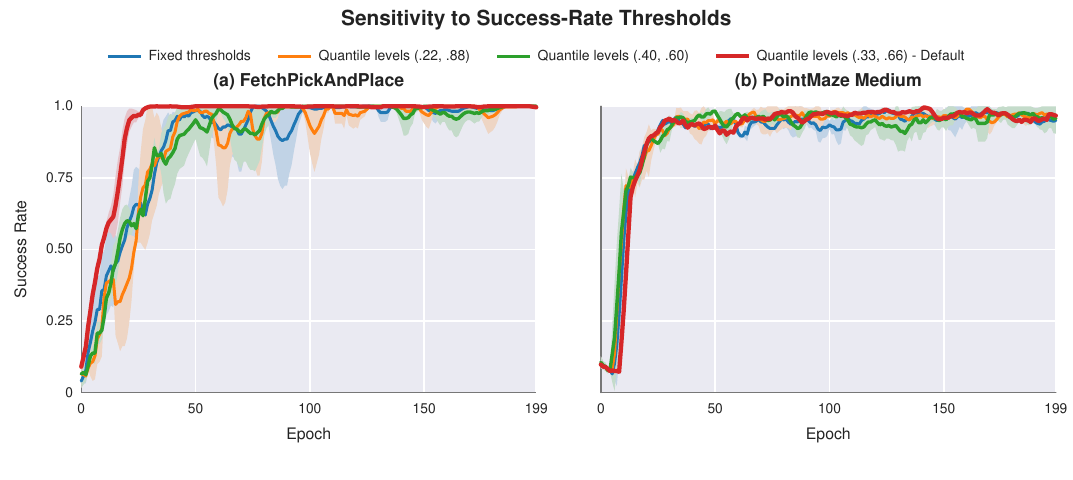}
    \caption{
    Sensitivity to the success-rate threshold on
    \texttt{FetchPickAndPlace} and \texttt{PointMaze-Medium} across 2 seeds. We compare the
    default quantile levels \((Q_{0.33},Q_{0.66})\) with
    \((Q_{0.22},Q_{0.88})\), \((Q_{0.40},Q_{0.60})\), and environment-specific
    fixed thresholds. The fixed thresholds are \((0.30,0.65)\) for
    \texttt{FetchPickAndPlace} and \((0.30,0.60)\) for
    \texttt{PointMaze-Medium}.
    }
    \label{fig:success_rate_threshold_sensitivity}
\end{figure}

\begin{figure*}[t]
    \centering
    \includegraphics[width=\textwidth]
    {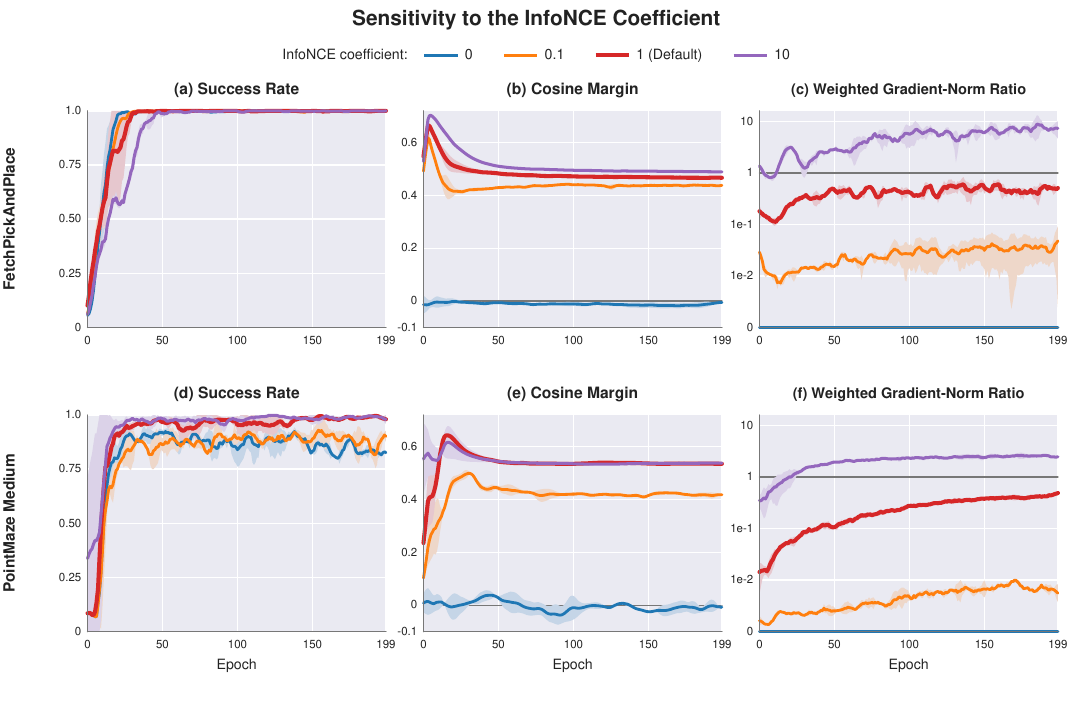}
    \caption{
    Sensitivity to the InfoNCE weight $\alpha_{\mathrm{NCE}}$ on \texttt{FetchPickAndPlace} (top row) and \texttt{PointMaze Medium} (bottom row). Solid curves and shaded regions report the mean and standard deviation across 2 independent seeds.(a) Evaluation success rate. (b) Cosine margin, which measures the average similarity gap between matched future-goal pairs and in-batch negative pairs. (c) Weighted InfoNCE-to-TD gradient-norm ratio, which measures the relative magnitudes of the gradients induced by the InfoNCE/TD losses on the shared observation--action and goal encoders.
    }
    \label{fig:infonce_weight}
\end{figure*}

\subsection{Mathematical Definition of the Critic Signal}
To make the actor-guiding critic-signal analysis in Figure~\ref{fig:critic_signal} reproducible, we detail its offline fixed-goal evaluation protocol below.

We conduct an offline fixed-goal analysis to examine whether the critic provides a spatially informative signal for actor optimization. For each
\texttt{PointMaze} layout, we fix one desired goal \(g^\star\), shown as the red star, and enumerate all reachable non-wall cells. At the center of each cell \(c\), we construct an at-rest observation
\begin{equation}
    \mathbf{o}_c =
    \left[x_c,y_c,0,\ldots,0\right],
\end{equation}
where \((x_c,y_c)\) denotes the Cartesian coordinate of the cell center and all velocity components are set to zero.

For every method \(m\), we load its method-specific observation and goal normalizers, deterministic actor, and critic checkpoints. Let \(\bar{\mathbf{o}}_c\) and \(\bar{g}^\star\) denote the corresponding normalized inputs. The action evaluated at cell \(c\) is
\begin{equation}
    \mathbf{a}^{(m)}_c
    =
    \pi_{\nu_m}
    \left(
        \bar{\mathbf{o}}_c,
        \bar{g}^\star
    \right).
\end{equation}

All compared methods use the same deterministic actor architecture—a three-layer MLP—but retain their own learned actor parameters:
\begin{equation}
    \pi_{\nu_m}(\bar{\mathbf{o}},\bar{g})
    =
    a_{\max}
    \tanh\left(
        \operatorname{MLP}_{\nu_m}
        ([\bar{\mathbf{o}};\bar{g}])
    \right).
\end{equation}

For CRL and TD-InfoNCE, the recorded actor-guiding signal is the unscaled cosine similarity between the observation--action and goal representations:
\begin{equation}
\begin{aligned}
    S_m(\mathbf{o}_c,g^\star)
    &=
    \left(
        \widehat{\mathbf{z}}^{\mathrm{sa}}_{m,c}
    \right)^\top
    \widehat{\mathbf{z}}^{\mathrm{g}}_{m},\\
    \widehat{\mathbf{z}}^{\mathrm{sa}}_{m,c}
    &=
    \frac{
        f_{\psi_m}(
            \bar{\mathbf{o}}_c,
            \mathbf{a}^{(m)}_c
        )
    }{
        \left\|
        f_{\psi_m}(
            \bar{\mathbf{o}}_c,
            \mathbf{a}^{(m)}_c
        )
        \right\|_2
    },\\
    \widehat{\mathbf{z}}^{\mathrm{g}}_{m}
    &=
    \frac{
        \phi_{\omega_m}(\bar{g}^\star)
    }{
        \left\|
        \phi_{\omega_m}(\bar{g}^\star)
        \right\|_2
    },
\end{aligned}
\end{equation}
where
\(m\in\{\mathrm{CRL},\mathrm{TD\text{-}InfoNCE}\}\).

In contrast, ARCPO records the output of its reward-grounded TD value head:
\begin{equation}
\begin{aligned}
    S_{\mathrm{ARCPO}}(\mathbf{o}_c,g^\star) 
    =
    Q_{\Theta}
    \left(
        \bar{\mathbf{o}}_c,
        \mathbf{a}^{(\mathrm{ARCPO})}_c,
        \bar{g}^\star
    \right) \\
    =
    h_{\theta}\left(
        \left[
            \widehat{\mathbf{z}}^{\mathrm{sa}}_{\mathrm{ARCPO},c};
            \widehat{\mathbf{z}}^{\mathrm{g}}_{\mathrm{ARCPO}}
        \right]
    \right),
\end{aligned}
\end{equation}
where \(\widehat{\mathbf{z}}^{\mathrm{sa}}_{\mathrm{ARCPO},c}\) and \(\widehat{\mathbf{z}}^{\mathrm{g}}_{\mathrm{ARCPO}}\) are the \(\ell_2\)-normalized ARCPO encoder outputs, defined as above with \(m=\mathrm{ARCPO}\), and \([\cdot\,;\,\cdot]\) denotes feature concatenation.

The value assigned to cell \(c\) in each heatmap is therefore \(S_m(\mathbf{o}_c,g^\star)\). CRL and TD-InfoNCE use a contrastive cosine score, whereas ARCPO uses a reward-grounded TD action value.

\subsection{Additional Ablation Study}
\paragraph{Critic Ablation with a Shared ARC.}
We evaluate all critic variants using the same offline fixed-goal protocol defined above for the actor-guiding critic-signal analysis: we fix the desired goal, enumerate all reachable cells, and evaluate the actor-induced action and the corresponding critic signal at the same at-rest observation in each cell. All variants use the same ARC mechanism and hyperparameters, actor architecture, training configuration, and evaluation protocol, while differing only in the critic design.

As shown in Figure~\ref{fig:shared_arc_critic_signals}, the ARCPO dual-head critic exhibits the strongest agreement with geodesic goal proximity. Its signal generally increases as the agent approaches the goal while respecting the spatial structure induced by the maze corridors. The bidirectional and forward InfoNCE critics also capture substantial spatial information, but exhibit more local variation in their state rankings. In contrast, the TD-only critic produces a constant signal over the reachable cells and therefore provides no meaningful spatial ordering.

\paragraph{Sensitivity to the Success-Rate Threshold.}
We investigate sensitivity of the self-calibrated threshold rule to the quantile levels. We compare the default quantile pair \((Q_{0.33},Q_{0.66})\) with the alternative pairs \((Q_{0.22},Q_{0.88})\) and \((Q_{0.40},Q_{0.60})\), as well as
environment-specific fixed thresholds, on both manipulation and navigation tasks.

As shown in Figure~\ref{fig:success_rate_threshold_sensitivity}, the default
pair \((Q_{0.33},Q_{0.66})\) provides the fastest convergence on \texttt{FetchPickAndPlace} and reaches near-perfect success. On \texttt{PointMaze-Medium}, all thresholds converge to similarly high success rates, with only minor differences in late-stage performance. Overall, these results indicate that \((Q_{0.33},Q_{0.66})\) provides a well-balanced and robust default across tasks with different learning dynamics.

\paragraph{Sensitivity to the InfoNCE Coefficient.}
We vary the InfoNCE coefficient $\alpha_{\mathrm{NCE}}\in\{0,0.1,1,10\}$ while keeping all other training settings fixed. As shown in Figure~\ref{fig:infonce_weight}, all configurations eventually achieve near-perfect success on \texttt{FetchPickAndPlace}, although \(\alpha_{\mathrm{NCE}}=10\) converges more slowly. On \texttt{PointMaze-Medium}, \(\alpha_{\mathrm{NCE}}\in\{1,10\}\) outperforms the two smaller coefficients, with both settings achieving comparable late-stage success.

When \(\alpha_{\mathrm{NCE}}=0\), the cosine margin remains close to zero, suggesting the TD objective alone does not explicitly enforce separation between matched observation--action--goal pairs and in-batch negative goals. Although this representation is sufficient for \texttt{FetchPickAndPlace}, it provides less structured goal-discriminative supervision for the longer-horizon, sparse-reward navigation task, where the agent attains a lower success rate in \texttt{PointMaze-Medium}. Setting \(\alpha_{\mathrm{NCE}}=0.1\) produces a positive cosine
margin, but its late-stage weighted InfoNCE-to-TD gradient-norm ratio remains small, indicating that the contrastive objective has only a limited influence on the shared critic-trunk update at this stage.

Increasing the coefficient to \(\alpha_{\mathrm{NCE}}=1\) produces clear representation separation and a non-negligible contrastive contribution while keeping the TD gradient dominant. In contrast, \(\alpha_{\mathrm{NCE}}=10\) provides only a marginal additional increase in the cosine margin, while causing the weighted InfoNCE gradient to dominate the shared critic-trunk gradient norm. This stronger contrastive emphasis does not provide a consistent performance improvement and is accompanied by slower convergence on \texttt{FetchPickAndPlace}. Taken together, these results support \(\alpha_{\mathrm{NCE}}=1\) as a well-balanced default rather than a universally optimal coefficient.

\providecommand{\ablresult}[2]{\mbox{$#1\mathbin{\pm}#2$}}
\providecommand{\bestablresult}[2]{\mbox{$\mathbf{#1\mathbin{\pm}#2}$}}

\begin{table}[t]
    \centering
    {%
    \fontsize{7.6}{8.4}\selectfont
    \setlength{\tabcolsep}{0.35mm}
    \renewcommand{\arraystretch}{1.15}
    \begin{tabular}{@{}llccc@{}}
        \toprule
        Task & Metric
        & \shortstack{\textbf{ARCPO}\\\textbf{(Ours)}}
        & \shortstack{ARC +\\DDPG}
        & \shortstack{HER +\\Dual-Head Critic} \\
        \midrule
        \multirow{2}{*}{\shortstack[l]{\texttt{PointMaze}\\\texttt{Large}}}
        & Final SR
        & \bestablresult{0.538}{0.021} & \ablresult{0.054}{0.016} & \ablresult{0.447}{0.010} \\
        & AUC
        & \bestablresult{0.486}{0.010} & \ablresult{0.057}{0.010} & \ablresult{0.448}{0.013} \\
        \midrule
        \multirow{2}{*}{\shortstack[l]{\texttt{Block}\\\texttt{Rot. XYZ}}}
        & Final SR
        & \bestablresult{0.805}{0.011} & \ablresult{0.669}{0.134} & \ablresult{0.297}{0.020} \\
        & AUC
        & \bestablresult{0.526}{0.025} & \bestablresult{0.526}{0.111} & \ablresult{0.145}{0.013} \\
        \bottomrule
    \end{tabular}
    }
    \caption{
    Component ablation on \texttt{PointMaze-Large} and \texttt{HandBlockRotateXYZ}. Final SR is the mean evaluation success rate over the last 10 epochs of each run, and AUC is the normalized AUC defined in Table~\ref{tab:complete_auc}. Entries report the mean \(\pm\) sample standard deviation across 4 independent runs. The best mean in each row is shown in \textbf{bold}, and means tied at three decimals are both shown in bold. The ARCPO runs in this table share the training pipeline of the ablation variants, so their values may differ slightly from Table~\ref{tab:complete_auc}.
    }
    \label{tab:supp-component-ablation}
\end{table}

\paragraph{Component Ablation on Harder Tasks.}
We extend the component ablation in the main text from \texttt{PointMaze-Medium} to \texttt{PointMaze-Large} and \texttt{HandBlockRotateXYZ}. ARC + DDPG keeps the adaptive replay curriculum but replaces the dual-head critic with a standard DDPG critic, whereas HER + Dual-Head Critic keeps the dual-head critic but replaces ARC with uniform HER replay. All other training settings follow ARCPO.

As shown in Table~\ref{tab:supp-component-ablation}, neither component alone matches ARCPO on both tasks, and the main bottleneck differs between the two task families. On \texttt{PointMaze-Large}, replacing the dual-head critic reduces the final success rate from 0.538 to 0.054, whereas replacing ARC reduces it to 0.447. This suggests that critic learning is the main bottleneck in long-horizon navigation, where sparse TD targets alone provide little guidance for actor updates. On \texttt{HandBlockRotateXYZ}, replacing ARC reduces the final success rate from 0.805 to 0.297, whereas ARC + DDPG reaches a comparable AUC but a lower final success rate (0.669) with substantially larger variance across runs. This suggests that replay selection is the main bottleneck on this dexterous manipulation task. Overall, these results indicate that ARC and future-guided policy optimization play complementary roles, and only their combination performs strongly on both tasks.

\begin{table}[t]
    \centering
    {%
    \fontsize{7.6}{8.4}\selectfont
    \setlength{\tabcolsep}{1.6mm}
    \renewcommand{\arraystretch}{1.15}
    \begin{tabular}{@{}llcc@{}}
        \toprule
        Task & Metric
        & \shortstack{\textbf{ARCPO}\\\textbf{(Ours)}}
        & \shortstack{Fixed\\Exponential} \\
        \midrule
        \multirow{2}{*}{\shortstack[l]{\texttt{PointMaze}\\\texttt{Large}}}
        & Final SR
        & \bestablresult{0.538}{0.021} & \ablresult{0.454}{0.009} \\
        & AUC
        & \bestablresult{0.486}{0.010} & \ablresult{0.462}{0.012} \\
        \midrule
        \multirow{2}{*}{\shortstack[l]{\texttt{Block}\\\texttt{Rot. XYZ}}}
        & Final SR
        & \bestablresult{0.805}{0.011} & \ablresult{0.590}{0.064} \\
        & AUC
        & \bestablresult{0.526}{0.025} & \ablresult{0.287}{0.018} \\
        \bottomrule
    \end{tabular}
    }
    \caption{
    Success-rate feedback versus a predetermined schedule for the curriculum weighting coefficient \(\lambda\). Both variants use the dual-head critic with the same \(\lambda_0\) and \(\lambda_{\max}\). Fixed Exponential removes the success-rate feedback and increases \(\lambda\) at a constant rate until it reaches \(\lambda_{\max}\) at epoch 150. Metrics and formatting follow Table~\ref{tab:supp-component-ablation}; all entries use 4 independent runs.
    }
    \label{tab:supp-feedback-ablation}
\end{table}

\begin{figure}[t]
    \centering
    \includegraphics[width=\columnwidth]
    {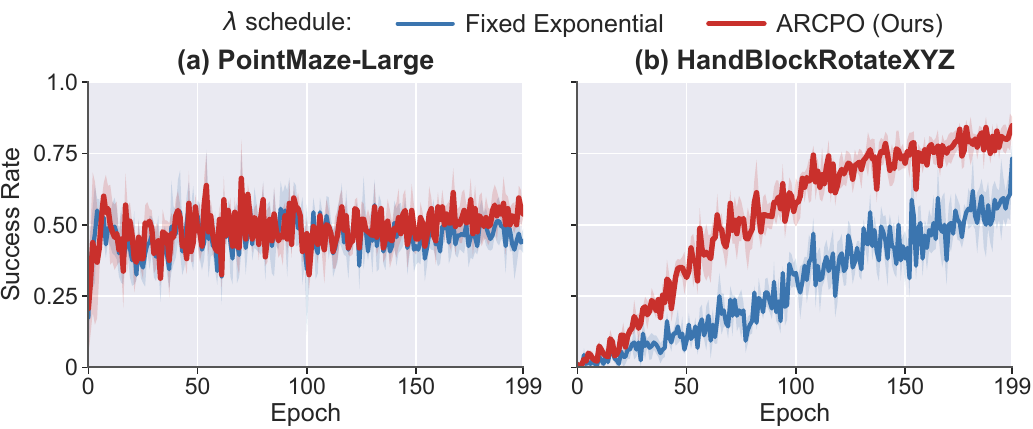}
    \caption{
    Learning curves of ARCPO and Fixed Exponential on \texttt{PointMaze-Large} and \texttt{HandBlockRotateXYZ}. Solid curves and shaded regions report the mean and standard deviation of the unsmoothed evaluation success rate across 4 independent runs.
    }
    \label{fig:supp-lambda-schedule}
\end{figure}

\paragraph{Success-Rate Feedback versus a Predetermined Schedule.}
In ARC, the success rate determines how fast \(\lambda\) increases, rather than whether it increases. To separate the benefit of success-rate feedback from that of simply increasing \(\lambda\) over training, we compare ARC with Fixed Exponential, a predetermined schedule that uses the same dual-head critic, \(\lambda_0\), and \(\lambda_{\max}\). Fixed Exponential removes the success-rate feedback and keeps the update rate at \(\eta_e=\ln(\lambda_{\max}/\lambda_0)/150\) for all epochs, so that \(\lambda\) follows a CHER-style exponential schedule and reaches \(\lambda_{\max}\) at epoch 150.

As shown in Table~\ref{tab:supp-feedback-ablation}, Fixed Exponential underperforms ARC in both final success rate and AUC on both tasks. The gap is largest on \texttt{HandBlockRotateXYZ}, where the final success rate drops from 0.805 to 0.590 and the AUC from 0.526 to 0.287. Figure~\ref{fig:supp-lambda-schedule} further shows that this gap opens early and persists throughout training, indicating that the predetermined schedule delays learning rather than only lowering the final performance. On \texttt{PointMaze-Large}, the two schedules remain close for most of training, and ARC mainly improves late-stage performance (0.538 versus 0.454 final success rate). These results suggest that aligning the curriculum shift with the agent's measured learning stage, rather than with the epoch count, benefits learning, and that this benefit is most pronounced when the appropriate pace of the shift is difficult to set in advance.

We keep \(\lambda\) non-decreasing by design. Since the epoch-level success rate is noisy, allowing \(\lambda\) to decrease would repeatedly shift the replay distribution in response to transient drops and destabilize the data on which the critic is trained. Instead, ARC slows the shift when the success rate falls below \(\theta_e^{\mathrm{low}}\). Since these controls cover two tasks and one predetermined schedule, they support the benefit of success-rate feedback in these settings, rather than its superiority over all predetermined schedules.

\end{document}